\documentclass{article}

\usepackage{microtype}
\usepackage{graphicx}
\usepackage{subcaption}
\usepackage{booktabs}
\usepackage{hyperref}

\usepackage[preprint]{icml2027}

\usepackage{amsmath}
\usepackage{amssymb}
\usepackage{mathtools}
\usepackage{amsthm}
\usepackage[capitalize,noabbrev]{cleveref}

\usepackage{multirow}
\usepackage{colortbl}
\usepackage{tabularx}
\usepackage{arydshln}
\usepackage{pifont}
\usepackage{tikz}
\usepackage{calc}
\usetikzlibrary{arrows.meta,calc}
\definecolor{catgray}{HTML}{F0F0F0}

\definecolor{uprU}{HTML}{3F97D3}\definecolor{uprN}{HTML}{7C5FB5}
\definecolor{uprP}{HTML}{E5602A}\definecolor{uprR}{HTML}{F0AE14}
\newcommand{\unipr}{UniPR}
\newcommand{\uniprlogo}{\textbf{\textcolor{uprU}{U}\textcolor{uprN}{ni}\textcolor{uprP}{P}\textcolor{uprR}{R}}}
\colorlet{eqF}{uprR!24}\colorlet{eqV}{uprU!20}\colorlet{eqG}{uprN!20}\colorlet{eqE}{uprP!18}\colorlet{eqN}{black!8}
\newcommand{\eqbox}[3]{\tikz[remember picture,baseline=(#1.base)]\node[fill=#2,inner xsep=2pt,inner ysep=1.5pt,outer sep=0pt](#1){$\vphantom{\Pi_j(S_W)}#3$};}
\newcommand{\eqlab}[1]{\mathclap{\text{\scriptsize\strut #1}}}
\tikzset{eqarrow/.style={->,line width=.6pt,>={Straight Barb[length=2pt,width=3.6pt]}},eqnote/.style={font=\scriptsize,inner xsep=1.5pt,inner ysep=1.8pt,outer sep=0pt}}
\definecolor{figB}{HTML}{DCE9F7}\definecolor{figP}{HTML}{DDD7EF}\definecolor{figO}{HTML}{FAE0D5}
\newcommand{\eqkey}[2]{{\setlength{\fboxsep}{1.2pt}\colorbox{#1}{$#2$}}}

\theoremstyle{plain}

\theoremstyle{definition}

\theoremstyle{remark}

\icmltitlerunning{Compiling Omni-Modality via Unified Programmatic Representation}

\usepackage[skins]{tcolorbox}
\definecolor{winbar}{HTML}{F3F3F3}\definecolor{winframe}{HTML}{B8BDC3}\definecolor{wintext}{HTML}{2D3136}
\definecolor{winteal}{HTML}{247B73}\definecolor{winmuted}{HTML}{7A8088}
\definecolor{winred}{HTML}{FF5F57}\definecolor{winyellow}{HTML}{FEBC2E}\definecolor{wingreen}{HTML}{28C840}
\newcommand{\windot}[1]{\tikz[baseline=-0.62ex]{\filldraw[fill=#1,draw=#1!78!black,line width=0.2pt] (0,0) circle (2.1pt);}}
\newcommand{\wincontrols}{\windot{winred}\hspace{3.2pt}\windot{winyellow}\hspace{3.2pt}\windot{wingreen}}
\newcommand{\winfont}{\fontencoding{T1}\fontfamily{zi4}\selectfont}
\newtcolorbox{defwindow}[1]{%
  enhanced jigsaw, colback=white, colframe=winframe, colbacktitle=winbar,
  boxrule=0.8pt, arc=4pt, outer arc=4pt, boxsep=0pt,
  left=7pt, right=7pt, top=5.5pt, bottom=5.5pt,
  lefttitle=7pt, righttitle=7pt, toptitle=3.6pt, bottomtitle=3.6pt, titlerule=0.6pt,
  before skip=7pt, after skip=7pt,
  title={\wincontrols\hfill{\normalfont\normalsize\bfseries\textcolor{wintext}{#1}}\hfill\phantom{\wincontrols}}}
\newcommand{\winhead}[1]{{\bfseries\textcolor{winteal}{\#\# #1}}}
\newcommand{\winrow}[3]{\makebox[13pt][l]{#1}\makebox[37pt][l]{#2}: #3\par}
\newcommand{\winnote}[1]{\hfill\textcolor{winmuted}{#1}}

\renewcommand{\today}{December 31, 2026}
\hypersetup{pdfsubject={}}

\begin{document}

\twocolumn[
  \icmltitle{Compiling Omni-Modality via \textcolor{uprU}{U}\textcolor{uprN}{ni}fied \textcolor{uprP}{P}rogrammatic \textcolor{uprR}{R}epresentation}

  \icmlsetsymbol{equal}{*}

  \begin{icmlauthorlist}
    \icmlauthor{Yanlin Li}{nus}
    \icmlauthor{Hongzhan Lin}{nus}
    \icmlauthor{Meng Luo}{nus}
    \icmlauthor{Mong-Li Lee}{nus}
    \icmlauthor{Wynne Hsu}{nus}
  \end{icmlauthorlist}

  \icmlaffiliation{nus}{National University of Singapore, Singapore. Email: Yanlin Li \textless{}yanlin.li@u.nus.edu\textgreater{}}

  \icmlcorrespondingauthor{Hongzhan Lin}{danielhzlin@nus.edu.sg}

  \icmlkeywords{Omni-Modal Generation, Program Synthesis, Interleaved Generation, Analysis by Synthesis}

  \vskip 0.3in
]

\printAffiliationsAndNotice{}

\begin{abstract}
  Multimodal large language models are moving toward omni-modality, where a system comprehends and generates content across arbitrary combinations of modalities. This requires understanding and generation to work in synergy, so that content inferred from the inputs carries over into every output. However, unified models leave the two semantically misaligned, while agentic systems connect them through prompts whose unspecified details are sampled from each generator's learned distribution. To fill the gap, we introduce \unipr{}, a Unified Programmatic Representation that expresses omni-modal content as one executable program shared by understanding and generation. Its declarative layer specifies facts, entities, relations and timed events, which its realization layer renders in each modality through code. We build a training-free system that decompiles inputs into the program, compiles it into omni-modal outputs and revises it across turns with one pretrained multimodal model. Experiments show that \unipr{} matches systems with dedicated generative models in semantic quality, achieves stronger synergy than existing unified models and preserves content across modalities, turns, inputs and time. Overall, executable programs serve as a unified representation for omni-modality and make multimodal generation transparent, controllable and editable. The project website is \url{https://Omni-Galaxies.github.io/UniPR}.
\end{abstract}

\section{Introduction}
\label{sec:intro}

\begin{figure*}[t]
  \centering
  \includegraphics[width=\textwidth]{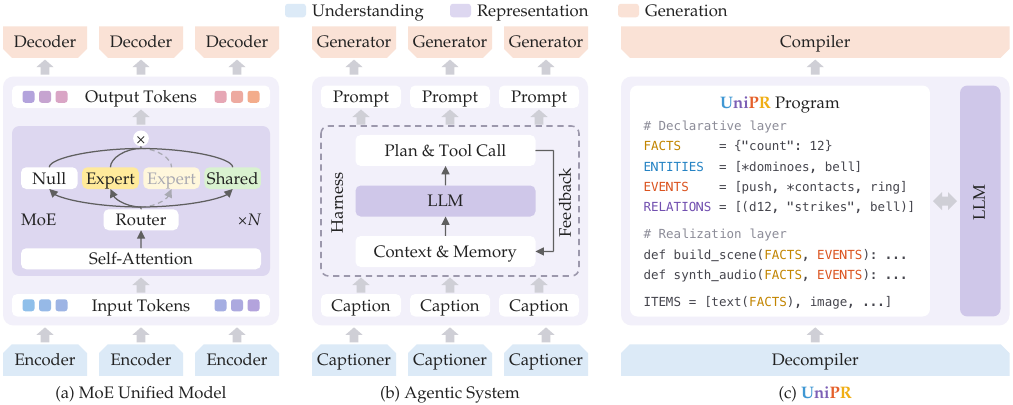}
  \caption{\textbf{Comparison of representative omni-modal architectures.} (a) An MoE unified model links understanding and generation through implicit latent features in a single backbone. (b) An agentic system coordinates captioners and generators via an LLM with natural-language captions and prompts. (c) \unipr{} uses one executable program read and written by an LLM, into which inputs are decompiled and from which outputs are compiled.}
  \label{fig:teaser}
\end{figure*}

Many real-world tasks span multiple modalities across both inputs and outputs. Reconstructing a traffic accident, for example, draws on dashcam footage, scene photographs and recorded witness accounts to produce a written report, a scale diagram and a 3D animation of the collision. All three outputs depict the same event, so vehicle positions, trajectories and the moment of impact must agree with one another and with the original evidence. A vehicle drawn in the wrong lane, or an impact shown a second early, can affect the conclusion. Tasks of this kind call for omni-modality, the ability to understand and generate interleaved content across arbitrary combinations of modalities~\cite{unim,omniio}. In such tasks, every output must convey the content inferred from the inputs, which requires understanding and generation to be unified rather than separate. Where and how they are unified determines how faithfully that content is preserved from understanding to generation.

Existing approaches unify understanding and generation at either the architecture or system level. 1) At the architecture level, the unified models illustrated in \cref{fig:teaser}(a) integrate all modalities into a single end-to-end backbone~\cite{mingomni,mingflash,unimoe2} and link understanding to generation through learned latent features. Perception, reasoning and synthesis become entangled within a single opaque network, confining the inferred content to uninterpretable latent features. Errors cannot be localized to a specific stage, which hinders targeted optimization. Prior studies show that these models often fail to carry what they understand into generation~\cite{realunify} and do not preserve semantic equivalence across output modalities~\cite{vgubench}. A shared backbone thus unifies understanding and generation in computation but not in semantics. 2) At the system level, agentic systems unify the two in a central reasoning core. As \cref{fig:teaser}(b) depicts, a (multimodal) large language model serves as this core, interpreting the inputs and planning the outputs before it dispatches specialized generative models through natural-language prompts~\cite{hugginggpt,unim,omniio,evidence2action,factarena}. However, natural language is inherently abstract. A prompt constrains the plausible outputs without determining a unique realization, leaving each generator to sample the unspecified pixels, frames and sounds from its own learned conditional distribution. In the accident above, a diagram and an animation that satisfy the same prompt can still place the vehicles in different lanes. Such systems thus unify understanding and generation in reasoning but not in realization.

Omni-modality therefore requires unifying understanding and generation in both semantics and realization. This calls for one shared representation of the content, constructed by understanding and realized by generation. 1) On the one hand, unification in semantics requires the representation to be transparent, so that generation works from the exact content inferred by understanding and errors can be traced to their source. 2) On the other hand, unification in realization requires it to be controllable, so that its specifications determine the outputs instead of leaving each generator to sample them. Together, these properties make the representation editable, since a local revision propagates to every output. Omni-modal generation then becomes a process that people can inspect, steer and refine.

To this end, we propose \uniprlogo{}, a \underline{Uni}fied \underline{P}rogrammatic \underline{R}epresentation that instantiates this shared representation as a single executable program that can be read and edited. As shown in \cref{fig:teaser}(c), its declarative and realization layers unify understanding and generation in semantics and realization respectively. The declarative layer holds facts, entities, relations and timed events in named variables and data structures. Understanding decompiles inputs into this layer, where extracted objects, positions and time intervals become values that generation reuses directly. The realization layer contains modality-specific rendering code that reads these values. Generation compiles the program into omni-modal outputs, whose geometry, motion, timing and non-speech sound are computed rather than sampled. Because graphics engines, sound synthesizers and document tools are programmable, all modalities share the same variables, and changing one value updates every dependent output. One pretrained multimodal model writes, reviews and edits the program without additional training, while graphics engines, event-driven sound synthesizers and a text-to-speech model execute it. The program remains available for verification before output and revision in later turns.

We evaluate \unipr{} on omni-modal understanding and generation with UniM-90~\cite{unim,omniio} and on their synergy with RealUnify~\cite{realunify}. On UniM-90, \unipr{} attains semantic quality comparable to that of systems with dedicated generative models and higher interleaved coherence than same-backbone coding agents. On RealUnify, it achieves the highest total accuracy in both the Direct and Stepwise settings. When used as intermediate evidence for visual reasoning, images from \unipr{} yield higher accuracy than those from a neural image generator with the understanding model held fixed.

Our contributions are as follows:
\begin{itemize}
  \item We propose \unipr{}, an explicit, executable representation that unifies understanding and generation across all modalities through a single shared program.
  \item We develop a training-free system that decompiles inputs, compiles programs into answers and revises them across turns with one pretrained multimodal model.
  \item We show on two benchmarks and in four analyses that \unipr{} preserves content across modalities, turns, inputs and time, with semantic quality comparable to that of systems with neural generators.
\end{itemize}

\section{Related Work}
\label{sec:related}

\noindent \textbf{Omni-modal understanding and generation.}
Existing approaches broadly fall into two paradigms. Unified models integrate modalities within a single network. Any-to-any models represent modalities as discrete tokens in a shared autoregressive sequence~\cite{anygpt,unifiedio2,mio} or couple a language model with modality-specific diffusion decoders~\cite{nextgpt}, while image-text models employ a common backbone for understanding and generation~\cite{januspro,bagel,showo2,beers}. Recent any-to-any models adopt mixture-of-experts (MoE) backbones to accommodate more modalities~\cite{mingomni,mingflash,unimoe2}, as shown in \cref{fig:teaser}(a). The agentic systems depicted in \cref{fig:teaser}(b) instead unify understanding and generation in a central reasoning core, where a language model delegates perception and synthesis to specialist models~\cite{hugginggpt,unim,omniio}. \unipr{} differs from both paradigms in that understanding and generation share one executable program. As \cref{fig:teaser}(c) illustrates, inputs are decompiled into this program and answers are compiled from it without additional training.

\noindent \textbf{Code for multimodal generation.}
Code has attracted increasing interest as a medium for multimodal generation because programs are inspectable and editable, can be written by large language models, and explicitly specify structural properties such as object counts, legible text, spatial layout, event timing and physical dynamics. These characteristics have been exploited for structural precision in vector graphics, charts and interfaces~\cite{internsvg,januscoder}, for explicit control of layout, timing and motion in videos~\cite{code2video,moregen,vibevideoagent}, and for editable assets in 3D scenes~\cite{3dgpt,scenecraft,ll3m}, whereas audio generation through code remains at an early stage~\cite{probingaudio}. Hybrid systems keep the state of interactive worlds in a program and delegate its rendering to a neural video model~\cite{pwm,coder}. Scene programs have also been recovered from images~\cite{igllm,viga} and videos~\cite{4dcodebench}, and multimodal models have used code to draw intermediate sketches for visual reasoning~\cite{sketchpad}. Concurrent studies extend code to unified documents of text, images, video and audio~\cite{qwensvg} and to executable reconstructions of multimodal inputs for agent reasoning~\cite{omnisyntax}. \unipr{} uses code to specify the content of an interleaved answer rather than its individual media. The entities, relations, timed events and facts inferred from the inputs are defined once, and items in every modality are derived from them.

\section{Unified Programmatic Representation}
\label{sec:upr}

\subsection{Program Formulation}
\label{sec:formulation}
We study interleaved omni-modal understanding and generation. Given an instruction $q$ and a set of input media $X$, the goal is to produce an ordered sequence of items $Y=(y_1,\dots,y_n)$ spanning text, images, videos, audio, documents and 3D assets. The items of such an answer convey common content: a quantity stated in the text reappears as objects in an image, and an impact shown in a video is heard in its sound track. When each item is generated separately, nothing ensures that this common content agrees across items. We therefore express it in one shared representation, constructed by understanding from the inputs and realized by generation in every modality.

\begin{defwindow}{Definition of \unipr{}}
  \setlength{\parskip}{0pt}\setlength{\parindent}{0pt}\winfont\fontsize{7.6}{10}\selectfont\color{wintext}%
  {\bfseries\textcolor{winteal}{\# Unified Programmatic Representation}} $P=(D,G,I)$\par\vspace{3.5pt}
  \winhead{Declarative layer} $D=(F,V,\Gamma,E)$\winnote{specifies content}\par
  \winrow{\eqkey{eqF}{F}}{facts}{named values, e.g., counts and readings}
  \winrow{\eqkey{eqV}{V}}{entities}{each with its attributes}
  \winrow{\eqkey{eqG}{\Gamma}}{relations}{typed relations among entities}
  \winrow{\eqkey{eqE}{E}}{events}{timed on a shared clock}\vspace{3.5pt}
  \winhead{Realization layer} $G=(S,A,L)$\winnote{maps it to media}\par
  \winrow{\hspace{1.2pt}$S$}{scene}{constructs a 3D scene}
  \winrow{\hspace{1.2pt}$A$}{audio}{synthesizes sound from events}
  \winrow{\hspace{1.2pt}$L$}{layout}{composes figures and documents}\vspace{3.5pt}
  \winhead{Item list} $I$\par
  holds the text templates and places them with the\par
  rendered media in reading order
\end{defwindow}

The declarative layer is shared across modalities, whereas the realization layer contains modality-specific code. Inputs are described in the same form: each medium $x$ is abstracted into a layer $D_x=(F_x,V_x,\Gamma_x,E_x)$, so that understanding and generation operate on the same representation. In the example of \cref{fig:teaser}(c), the fact \texttt{count} parameterizes the dominoes constructed by $S$, the contact events in $E$ and the quantity reported in the text, and all modalities are thus derived from a single specification.

\begin{figure*}[t]
  \centering
  \includegraphics[width=\textwidth]{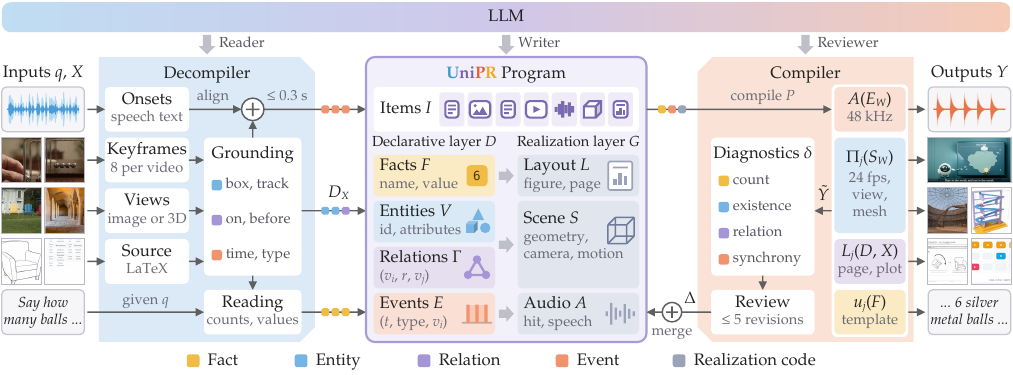}
  \caption{\textbf{Architecture of \unipr{}}. The decompiler grounds the inputs in entities, relations and events, aligns event times with measured onsets, and reads the facts that the instruction $q$ asks for. The program pairs the declarative layer $D$ with the realization layer $G$, and the compiler applies the operators of Eq.~\eqref{eq:exec} to it. Each round yields a draft $\tilde{Y}$ and diagnostics $\delta$, from which the reviewer derives patches $\Delta$.}
  \label{fig:overview}
\end{figure*}

\subsection{Program Execution}
\label{sec:compile}
Executing a program compiles it into the answer. Let $W$ denote the time window of an item on the shared clock, and let $S_W$ and $E_W$ denote the scene states and events within this window. Each item is realized by one of four operators,
\begin{equation}
  \rule[-18pt]{0pt}{39pt}%
  y_j\in\big\{\,
  \underbrace{\eqbox{qa}{eqF}{u_j(F)}}_{\eqlab{text}},\;
  \underbrace{\eqbox{qb}{eqV}{\Pi_j(S_W)}}_{\eqlab{image, video, 3D}},\;
  \underbrace{\eqbox{qc}{eqE}{A(E_W)}}_{\eqlab{audio}},\;
  \underbrace{\eqbox{qd}{eqG}{L_j(D,X)}}_{\eqlab{figure, document}}\,\big\}
  \begin{tikzpicture}[remember picture,overlay]
    \node[eqnote,text=uprR!72!black,anchor=south east] (na) at ([xshift=2pt,yshift=4pt]qa.north) {facts};
    \draw[eqarrow,uprR!85!black] (na.north west) -| ([xshift=4pt]qa.north);
    \node[eqnote,text=uprU!85!black,anchor=south west] (nb) at ([xshift=-13pt,yshift=4pt]qb.north) {scene states in $W$};
    \draw[eqarrow,uprU] (nb.north east) -| ([xshift=-15pt]qb.north);
    \node[eqnote,text=uprP,anchor=south west] (nc) at ([xshift=9pt,yshift=4pt]qc.north) {events in $W$};
    \draw[eqarrow,uprP] (nc.north east) -| ([xshift=7pt]qc.north);
  \end{tikzpicture}
  \label{eq:exec}
\end{equation}
where $u_j$ instantiates a text template with facts, $\Pi_j$ projects the scene through a camera for images and videos and extracts its geometry for 3D assets, $A$ renders events as a waveform, and $L_j$ composes a figure or document from the declarative layer and the input media. A video with a sound track combines $\Pi_j$ and $A$ over the same window, and utterances in $E$ are rendered by a text-to-speech model.

Execution is deterministic, so the program and the input media fully determine the answer, \mbox{$Y=\textsc{Compile}(P,X)$}. This representation thus unifies understanding and generation in both semantics and realization, making omni-modal generation transparent, controllable and editable.

\begin{table*}[!t]
  \centering
  \caption{Performance on UniM-90.
  Best results are in \textbf{bold} and second best are \underline{underlined}.
  \#Gen.\ counts the media among image, video, speech and non-speech audio that a system produces with a separate neural generator, excluding the lightweight speech synthesizer.}
  \label{tab:unim}
  \newcommand{\gcell}[1]{\textcolor{#1}{\rule[0.2ex]{1.4mm}{1.05mm}}}
  \newcommand{\gc}[3]{\ifnum#1>#2 \gcell{black!12}\else\gcell{#3}\fi}
  \newcommand{\genbar}[1]{\gc{1}{#1}{uprU}\kern0.35mm\gc{2}{#1}{uprN}\kern0.35mm\gc{3}{#1}{uprP}\kern0.35mm\gc{4}{#1}{uprR}}
  \newcommand{\tpie}[1]{\tikz[baseline=-0.75ex]{\path (0,0) circle (1.15mm); \fill[uprU] (0,0) -- (90:1.15mm) arc[start angle=90, end angle={90-3.6*#1}, radius=1.15mm] -- cycle;}}
  \newcommand{\tauc}[2]{\makebox[\widthof{00.0}][r]{#2}\kern0.8mm\tpie{#1}}
  \fontsize{8.5}{8.5}\selectfont
  \setlength{\tabcolsep}{2.2mm}
  \renewcommand{\arraystretch}{1.2}
  \setlength{\aboverulesep}{0pt}
  \setlength{\belowrulesep}{0pt}
  \begin{tabular}{c !{\color{black}\vrule width \lightrulewidth} l !{\color{black!16}\vrule width 0.45pt} c !{\color{black!16}\vrule width 0.45pt} cccc !{\color{black!16}\vrule width 0.45pt} cccc !{\color{black!16}\vrule width 0.45pt} c}
    \toprule
    \multicolumn{2}{l!{\color{black!16}\vrule width 0.45pt}}{\multirow{2}{*}[-2.5pt]{\textbf{Method}}}
    & \rule{0pt}{11pt}$\boldsymbol{\tau}\,{\uparrow}$
    & \multicolumn{4}{c!{\color{black!16}\vrule width 0.45pt}}{\textbf{Absolute $\uparrow$}}
    & \multicolumn{4}{c!{\color{black!16}\vrule width 0.45pt}}{\textbf{Relative $\uparrow$}}
    & \multirow{2}{*}[-2.5pt]{\textbf{\# Gen.\,$\downarrow$}} \\[3pt]
    \arrayrulecolor{black}
    \cmidrule[\lightrulewidth](lr){4-7}
    \cmidrule[\lightrulewidth](lr){8-11}
    \multicolumn{2}{l!{\color{black!16}\vrule width 0.45pt}}{} & \rule{0pt}{11pt}\textbf{(\%)} & \textbf{SQCS} & \textbf{ICS} & \textbf{StS} & \textbf{LeS} & \textbf{SQCS} & \textbf{ICS} & \textbf{StS} & \textbf{LeS} & \\[3.5pt]
    \midrule
    \multirow{4}{*}{\rotatebox[origin=c]{90}{\fontsize{7.2}{8}\selectfont\textbf{\textcolor{black!75}{\textit{\shortstack{Any-to-Any\\Models}}}}}}
    & \rule{0pt}{9pt}AnyGPT & \tauc{64.4}{64.4} & 14.8 & 38.6 & 13.5 & 20.4 & 9.5 & 24.8 & 8.7 & 13.1 & \genbar{3} \\
    & NExT-GPT & \tauc{80.0}{80.0} & 8.7 & 25.4 & 1.8 & 2.1 & 7.0 & 20.3 & 1.4 & 1.7 & \genbar{3} \\
    & MIO & \tauc{80.0}{80.0} & 18.7 & 54.9 & 2.9 & 3.7 & 14.9 & 43.9 & 2.3 & 2.9 & \genbar{2} \\
    & Ming-lite-omni 1.5 & \tauc{74.4}{74.4} & 62.8 & 65.3 & 35.9 & 69.4 & 46.7 & 48.6 & 26.7 & 51.7 & \genbar{2} \\
    \midrule
    \multirow{9}{*}[-2pt]{\rotatebox[origin=c]{90}{\fontsize{7.2}{8}\selectfont\textbf{\textcolor{black!75}{\textit{Agentic Systems}}}}}
    & \rule{0pt}{9.5pt}Codex {\color{black!55}\fontsize{7.5}{7.5}\selectfont (GPT-6.2 Sol)} & \tauc{40.0}{40.0} & 72.3 & 86.0 & 62.8 & 77.8 & 28.9 & 34.4 & 25.1 & 31.1 & \genbar{0} \\
    & UniMA {\color{black!55}\fontsize{7.5}{7.5}\selectfont (GPT-6.2 Sol)} & \tauc{80.0}{80.0} & 74.2 & 90.4 & 51.4 & 61.8 & 59.3 & 72.3 & 41.1 & 49.4 & \genbar{3} \\
    & Omni-IO {\color{black!55}\fontsize{7.5}{7.5}\selectfont (GPT-6.2 Sol)} & \tauc{100}{\textbf{100}} & 78.5 & \textbf{96.4} & 57.9 & 71.7 & 78.5 & \textbf{96.4} & 57.9 & 71.7 & \genbar{4} \\
    \cdashline{2-12}[2pt/2pt]
    & \rule{0pt}{9.5pt}Claude Code {\color{black!55}\fontsize{7.5}{7.5}\selectfont (Claude Sonnet 5.5)} & \tauc{40.0}{40.0} & 68.7 & 88.2 & 51.9 & 77.8 & 27.5 & 35.3 & 20.8 & 31.1 & \genbar{0} \\
    & UniMA {\color{black!55}\fontsize{7.5}{7.5}\selectfont (Claude Sonnet 5.5)} & \tauc{80.0}{80.0} & 72.4 & 91.7 & 51.4 & 60.4 & 57.9 & 73.3 & 41.1 & 48.3 & \genbar{3} \\
    & Omni-IO {\color{black!55}\fontsize{7.5}{7.5}\selectfont (Claude Sonnet 5.5)} & \tauc{100}{\textbf{100}} & 79.4 & 90.3 & 58.6 & \underline{83.3} & 79.4 & 90.3 & \underline{58.6} & \underline{83.3} & \genbar{4} \\
    \cdashline{2-12}[2pt/2pt]
    & \rule{0pt}{9.5pt}Antigravity {\color{black!55}\fontsize{7.5}{7.5}\selectfont (Gemini 4 Neon)} & \tauc{97.8}{\underline{97.8}} & \underline{81.0} & 83.2 & 58.9 & 74.4 & 79.2 & 81.3 & 57.6 & 72.8 & \genbar{0} \\
    & UniMA {\color{black!55}\fontsize{7.5}{7.5}\selectfont (Gemini 4 Neon)} & \tauc{80.0}{80.0} & \textbf{81.1} & 91.8 & 58.3 & 67.4 & 64.9 & 73.4 & 46.6 & 53.9 & \genbar{3} \\
    & Omni-IO {\color{black!55}\fontsize{7.5}{7.5}\selectfont (Gemini 4 Neon)} & \tauc{100}{\textbf{100}} & 79.9 & 91.7 & 57.7 & 71.1 & \underline{79.9} & \underline{91.7} & 57.7 & 71.1 & \genbar{4} \\
    \midrule
    \multirow{3}{*}{\rotatebox[origin=c]{90}{\fontsize{7.2}{8}\selectfont\textbf{\textcolor{black!75}{\textit{Ours}}}}}
    & \rule{0pt}{9.5pt}\textbf{\uniprlogo{}} {\color{black!55}\fontsize{7.5}{7.5}\selectfont (GPT-6.2 Sol)} & \tauc{42.2}{42.2} & 74.1 & 91.7 & \underline{85.0} & \textbf{100.0} & 31.3 & 38.7 & 35.9 & 42.2 & \genbar{0} \\
    & \textbf{\uniprlogo{}} {\color{black!55}\fontsize{7.5}{7.5}\selectfont (Claude Sonnet 5.5)} & \tauc{42.2}{42.2} & 74.8 & \underline{93.0} & 83.0 & \textbf{100.0} & 31.6 & 39.3 & 35.0 & 42.2 & \genbar{0} \\
    & \textbf{\uniprlogo{}} {\color{black!55}\fontsize{7.5}{7.5}\selectfont (Gemini 4 Neon)} & \tauc{100}{\textbf{100}} & 80.7 & 89.4 & \textbf{88.5} & \textbf{100.0} & \textbf{80.7} & 89.4 & \textbf{88.5} & \textbf{100.0} & \genbar{0} \\
    \bottomrule
  \end{tabular}%
\end{table*}

\section{Decompilation and Compilation}
\label{sec:system}

\cref{fig:overview} illustrates the pipeline, and \cref{alg:compile} summarizes the procedure. Decompilation lifts the input media into declarative layers, synthesis constructs a program from the instruction and these layers, and compilation executes the program and returns the rendered media as feedback for revision. All stages operate on the representation defined in \cref{sec:upr}. A single pretrained multimodal model serves as reader, writer and reviewer without task-specific training.

\begin{algorithm}[t]
\caption{Decompilation and compilation with \unipr{}}
\label{alg:compile}
\begin{algorithmic}[1]
  \STATE {\bfseries Input:} instruction $q$, media $X$, maximum revisions $K$, previous program $P_{\mathrm{prev}}$ if any
  \STATE $D_X\leftarrow$ \textsc{Decompile}$(X,q)$ \hfill Eq.~\eqref{eq:read}
  \IF{$P_{\mathrm{prev}}$ is given}
    \STATE $P^{(0)}\leftarrow$ \textsc{Edit}$(q,X,D_X,P_{\mathrm{prev}})$
  \ELSE
    \STATE $\hat{Y}\leftarrow$ \textsc{Plan}$(q,X,D_X)$
    \STATE $P^{(0)}\leftarrow$ \textsc{Synthesize}$(q,X,D_X,\hat{Y})$
  \ENDIF
  \FOR{$k=0$ {\bfseries to} $K$}
    \STATE $(\tilde{Y}^{(k)},\delta^{(k)})\leftarrow$ low-resolution \textsc{Compile}$(P^{(k)},X)$
    \STATE $\Delta^{(k)}\leftarrow$ \textsc{Review} of $P^{(k)}$ \hfill Eq.~\eqref{eq:review}
    \STATE {\bfseries if} accepted {\bfseries or} $k=K$ {\bfseries then break}
    \STATE $P^{(k+1)}\leftarrow P^{(k)}\oplus\Delta^{(k)}$
  \ENDFOR
  \STATE {\bfseries return} $Y\leftarrow$ \textsc{Compile}$(P^{(k)},X)$ and $P^{(k)}$ \hfill Eq.~\eqref{eq:exec}
\end{algorithmic}
\end{algorithm}

\subsection{Input Decompilation}
\label{sec:inversion}
Decompilation maps each input $x\in X$ to a declarative layer $D_x$. The entities, relations and events of a medium do not depend on the instruction, whereas the quantities that must be read precisely do. We accordingly factorize decompilation into two passes,
\begin{equation}
  D_x=\textsc{Decompile}(x,q)=\big(\,
  \underbrace{\eqbox{ra}{eqF}{F_x}}_{\eqlab{$q$-conditioned}},\;
  \underbrace{\eqbox{rb}{eqV}{V_x},\eqbox{rc}{eqG}{\Gamma_x},\eqbox{rd}{eqE}{E_x}}_{\eqlab{$q$-agnostic}}\,\big).
  \label{eq:read}
\end{equation}
The first pass is agnostic to $q$. It records entities, relations and events, and grounds each entity in the input through a bounding box, a track over keyframes or a time interval, depending on the modality. The second pass is conditioned on $q$ and on the output of the first. It extracts the facts on which the answer depends, such as counts, readings and chart values. Let $D_X$ denote the layers of all inputs.

Temporal information is further refined by signal analysis. Non-speech sounds are detected as onsets in the waveform and characterized by their strength, decay and dominant frequencies, while speech is transcribed into timed utterances. In videos, the timestamps of impacts and abrupt changes are aligned with the nearest sound onset or motion peak within a tolerance of 0.3\,s. Document pages are converted into \LaTeX{} source, and 3D assets are observed through four rendered views. Further details are provided in Appendix~\ref{app:inversion}.

\subsection{Program Synthesis and Editing}
\label{sec:synthesis}
Synthesis separates the planning of the answer from its realization in code. The model first composes a draft answer $\hat{Y}$, in which the text is complete and each media item is represented by a typed placeholder that describes its intended content. Conditioned on this draft, it then synthesizes the initial program $P^{(0)}$. Text segments become templates in $I$, placeholders become media items, and the quantities asserted in the draft are registered as facts in $F$. Entities and facts carried over from an input retain their identifiers and values, which links the answer to its source.

Programs are expressed as Python modules. Scenes are constructed in Blender, figures are produced by plotting or vector-graphics code, documents are typeset in \LaTeX{}, and sound is synthesized from the events. For physically simulated scenes, the events can be extracted from the simulated motion, which aligns the sound with the rendered dynamics.

\noindent \textbf{Multi-turn editing.}
An instruction in a later turn is treated as a transformation of the program. The model modifies the declarations and code affected by the instruction and retains the remainder. Continuing the example of \cref{fig:teaser}(c), the removal of the seventh of twelve dominoes is recorded as a fact, from which the revised program derives that six dominoes fall, five remain upright and the bell stays silent. The media of the preceding turn serve as a reference for the reviewer to detect unrequested changes.

\begin{table*}[!t]
  \centering
  \caption{Performance on RealUnify.
  Best results are in \textbf{bold} and second best are \underline{underlined}.}
  \label{tab:realunify}
  \fontsize{8.5}{8.5}\selectfont
  \setlength{\tabcolsep}{3.4mm}
  \renewcommand{\arraystretch}{1.2}
  \setlength{\aboverulesep}{0pt}
  \setlength{\belowrulesep}{0pt}
  \begin{tabular}{c !{\color{black}\vrule width \lightrulewidth} l !{\color{black!16}\vrule width 0.45pt} cc !{\color{black!16}\vrule width 0.45pt} cc !{\color{black!16}\vrule width 0.45pt} cc}
    \toprule
    \multicolumn{2}{l!{\color{black!16}\vrule width 0.45pt}}{\multirow{2}{*}[-2.5pt]{\textbf{Method}}}
    & \multicolumn{2}{c!{\color{black!16}\vrule width 0.45pt}}{\rule{0pt}{11pt}\textbf{UEG $\uparrow$}}
    & \multicolumn{2}{c!{\color{black!16}\vrule width 0.45pt}}{\textbf{GEU $\uparrow$}}
    & \multicolumn{2}{c}{\textbf{Total $\uparrow$}} \\[3pt]
    \arrayrulecolor{black}
    \cmidrule[\lightrulewidth](lr){3-4}
    \cmidrule[\lightrulewidth](lr){5-6}
    \cmidrule[\lightrulewidth](lr){7-8}
    \multicolumn{2}{l!{\color{black!16}\vrule width 0.45pt}}{} & \rule{0pt}{11pt}\textbf{Direct} & \textbf{Stepwise} & \textbf{Direct} & \textbf{Stepwise} & \textbf{Direct} & \textbf{Stepwise} \\[3.5pt]
    \midrule
    \multirow{10}{*}{\rotatebox[origin=c]{90}{\fontsize{7.2}{8}\selectfont\textbf{\textcolor{black!75}{\textit{Unified Multimodal Models}}}}}
    & \rule{0pt}{9pt}MIO & 14.5 & 18.3 & 25.8 & 20.3 & 19.0 & 19.1 \\
    & Janus-Pro & 25.0 & 25.2 & 25.3 & --- & 25.1 & --- \\
    & Show-o2 & 28.0 & 29.5 & 30.3 & --- & 28.9 & --- \\
    & OmniGen2 & 30.3 & 32.5 & 32.5 & 30.8 & 31.2 & 31.8 \\
    & UniWorld-V1 & 35.0 & 35.2 & 32.3 & 28.5 & 33.9 & 32.5 \\
    & Ovis-U1 & 31.2 & 39.3 & 39.0 & 29.5 & 34.3 & 35.4 \\
    & OneCAT & 37.5 & 39.0 & 31.3 & 29.3 & 35.0 & 35.1 \\
    & BAGEL & 32.7 & 47.7 & 39.3 & 35.8 & \underline{35.3} & 42.9 \\
    & Beers & 35.0 & 35.3 & 30.3 & 31.6 & 33.1 & 33.8 \\
    & Ming-lite-omni 1.5 & 29.3 & 30.5 & 37.0 & 29.3 & 32.4 & 30.0 \\[1.5pt]
    \midrule
    \multirow{6}{*}{\rotatebox[origin=c]{90}{\fontsize{7.2}{8}\selectfont\textbf{\textcolor{black!75}{\textit{Closed}}}}}
    & \rule{0pt}{9pt}Gemini 2.5 Pro {\color{black!55}\fontsize{7.5}{7.5}\selectfont (und.)} & --- & --- & \underline{54.8} & --- & --- & --- \\
    & GPT-Image-1 {\color{black!55}\fontsize{7.5}{7.5}\selectfont (gen.)} & 62.2 & --- & --- & --- & --- & --- \\
    & Gemini 2.5 Pro + GPT-Image-1 {\color{black!55}\fontsize{7.5}{7.5}\selectfont (und.\,+\,gen.)} & --- & 72.7 & --- & 31.8 & --- & 56.3 \\[1pt]
    \cdashline{2-8}[2pt/2pt]
    & \rule{0pt}{10pt}GPT-6.2 Sol {\color{black!55}\fontsize{7.5}{7.5}\selectfont (und.)} & --- & --- & \textbf{80.0} & --- & --- & --- \\
    & Nano Banana 3 {\color{black!55}\fontsize{7.5}{7.5}\selectfont (gen.)} & \underline{76.7} & --- & --- & --- & --- & --- \\
    & GPT-6.2 Sol + Nano Banana 3 {\color{black!55}\fontsize{7.5}{7.5}\selectfont (und.\,+\,gen.)} & --- & \underline{82.8} & --- & \underline{74.0} & --- & \underline{79.3} \\[1.5pt]
    \midrule
    \multirow{1}{*}[5pt]{\rotatebox[origin=c]{90}{\fontsize{7.2}{8}\selectfont\textbf{\textcolor{black!75}{\textit{Ours}}}}}
    & \rule[-8pt]{0pt}{22pt}\textbf{\uniprlogo{}} {\color{black!55}\fontsize{7.5}{7.5}\selectfont (GPT-6.2 Sol)} & \textbf{86.5} & \textbf{86.2} & \textbf{80.0} & \textbf{82.2} & \textbf{83.9} & \textbf{84.6} \\
    \bottomrule
  \end{tabular}%
\end{table*}

\subsection{Program Compilation and Review}
\label{sec:review}
Compilation makes the consequences of a program observable, which allows the content specified in $D$ to be compared with the media that the program produces. At round $k$, the program $P^{(k)}$ is compiled at low resolution into a draft $\tilde{Y}^{(k)}$, and runtime errors are returned to the model for repair. The constructed scene is then examined against the declarative layer. The resulting diagnostics $\delta^{(k)}$ cover the existence of each entity, the cardinality of each group, the validity of relations in a core spatial and temporal vocabulary, such as \textit{on}, \textit{left of} and \textit{before}, and the agreement between event times and the onsets of the synthesized sound. Given the draft and the diagnostics, the model reviews the program,
\begin{equation}
  \underbrace{\eqbox{sa}{eqN}{\vphantom{\tilde{Y}^{(k)}}\Delta^{(k)}}}_{\eqlab{patches}}=\textsc{Review}\big(
  \underbrace{\eqbox{sb}{figB}{\vphantom{\tilde{Y}^{(k)}}q,X,D_X}}_{\eqlab{request}},\,
  \underbrace{\eqbox{sc}{figP}{\vphantom{\tilde{Y}^{(k)}}P^{(k)}}}_{\eqlab{program}},\,
  \underbrace{\eqbox{sd}{figO}{\vphantom{\tilde{Y}^{(k)}}\tilde{Y}^{(k)},\delta^{(k)}}}_{\eqlab{render feedback}}\big).
  \label{eq:review}
\end{equation}
The reviewer infers from the request the content and the physical process that the answer should exhibit, compares them with the draft, and either accepts the program or returns localized patches $\Delta^{(k)}$ for the identified discrepancies. The program is updated as $P^{(k+1)}=P^{(k)}\oplus\Delta^{(k)}$, where $\oplus$ applies the patches and preserves the remaining code. The procedure terminates upon acceptance or after $K=5$ revisions, and the final program is compiled at full quality.

\noindent \textbf{Understanding through generation.}
Compilation also serves understanding. For questions that involve a visual transformation of the input, such as restoring permuted patches or tracing a route on a map, the model synthesizes a program that operates on the input media and compiles it into an intermediate image. The model then reasons over the computed visual state to derive the answer.

\section{Experiments}
\label{sec:exp}

\subsection{Settings}
\label{sec:settings}
\noindent \textbf{Benchmarks and evaluation metrics.}
We evaluate \unipr{} on UniM-90 and RealUnify~\cite{realunify}. UniM-90 is a subset of UniM~\cite{unim} with 90 interleaved instances covering 30 domains and seven modalities (text, image, audio, video, document, code and 3D), following Omni-IO~\cite{omniio}. RealUnify evaluates synergy on 1,000 instances covering Understanding Enhances Generation (UEG) and Generation Enhances Understanding (GEU). We report the SQCS, ICS, StS and LeS scores on UniM-90, and the accuracy on RealUnify.

\noindent \textbf{Baselines.}
On UniM-90, we compare \unipr{} with two families of methods, any-to-any models and agentic systems. The former are AnyGPT~\cite{anygpt}, NExT-GPT~\cite{nextgpt}, MIO~\cite{mio} and Ming-lite-omni 1.5~\cite{mingomni}, and the latter are the coding agents Codex~\cite{codex}, Claude Code~\cite{claudecode} and Antigravity~\cite{antigravity} alongside UniMA~\cite{unim} and Omni-IO~\cite{omniio}, which call generative models. The agentic systems and \unipr{} use GPT-6.2 Sol~\cite{gpt62}, Claude Sonnet 5.5~\cite{sonnet55} and Gemini 4 Neon~\cite{neon4} as backbones. On RealUnify, we compare \unipr{} with ten unified multimodal models~\cite{mio,januspro,showo2,omnigen2,uniworldv1,ovisu1,onecat,bagel,beers,mingomni} and four closed-source models~\cite{gemini25pro,gptimage1,gpt62,nanobanana3}. Implementation details and metrics are given in Appendices~\ref{app:impl} and~\ref{app:bench}.

\subsection{Main Results}
\label{sec:main}
\begin{figure*}[!t]
  \centering
  \includegraphics[width=\textwidth]{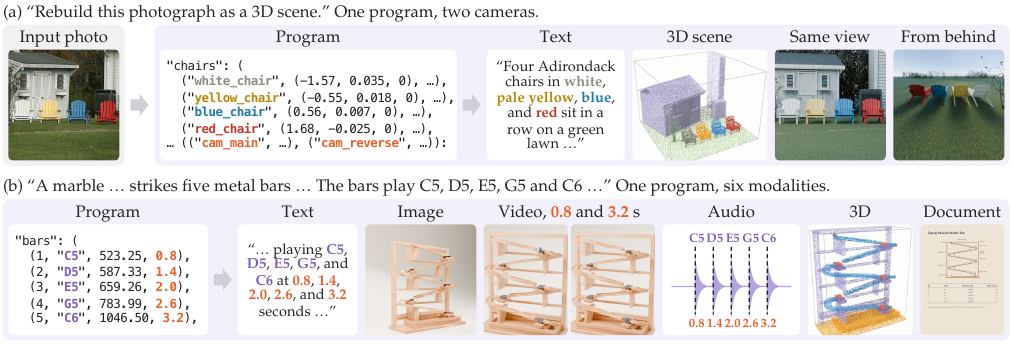}
  \caption{Programs and their outputs. (a) A photograph is decompiled into a program and rendered from two viewpoints. (b) A single program is compiled into six modalities. Matching colors mark the same quantity. 3D outputs are shown as point clouds.}
  \label{fig:cases}
\end{figure*}

\noindent $\blacktriangleright$ \textbf{\textit{Findings-1: \unipr{} matches systems with neural generators in semantic quality across the full omni-modal space.}}
As shown in \cref{tab:unim}, \unipr{} with Gemini 4 Neon achieves the highest relative SQCS of 80.7 among all methods. Under the same backbone, its absolute SQCS is comparable to those of UniMA (81.1) and Omni-IO (79.9), both of which rely on dedicated generative models for media synthesis. This parity indicates that program execution can replace neural media generators without compromising semantic quality. \unipr{} also outperforms Ming-lite-omni 1.5, the strongest any-to-any model, by 17.9 in absolute SQCS, and the margin widens to 34.0 in relative SQCS. The former measures semantic quality within the supported modalities, whereas the latter characterizes competence over the complete omni-modal space. Between the two, UniMA and Ming-lite-omni 1.5 decline by 16.2 and 16.1, while \unipr{} exhibits no degradation. We attribute this robustness to the program serving as a common representation, into which heterogeneous inputs are decompiled and from which heterogeneous outputs are compiled. \cref{fig:cases} illustrates both directions. A photograph is decompiled into a 3D scene that can be rendered from an unseen viewpoint, and a single program is compiled into an answer in six modalities.

\begin{figure*}[!t]
  \centering
  \includegraphics[width=\textwidth]{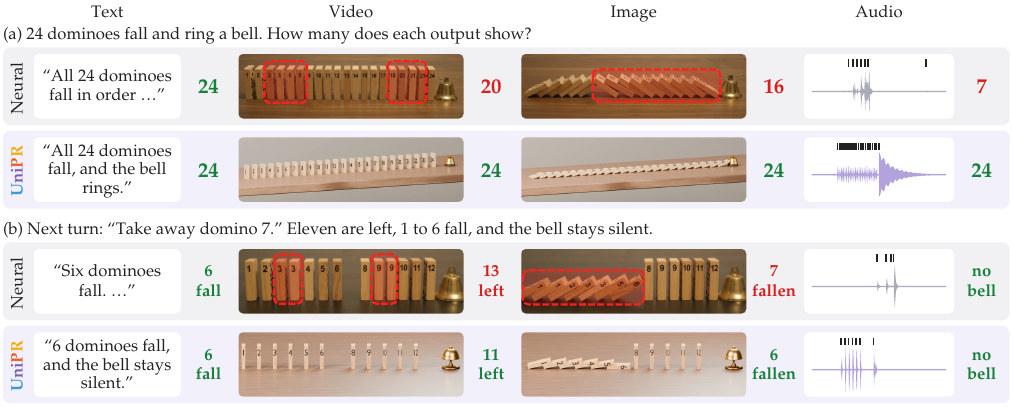}
  \caption{Consistency across modalities and turns. (a) Four outputs for one request with 24 dominoes. The number next to each output is the count it realizes, where the sound of \unipr{} contains 23 contacts and the bell. (b) Outputs of the second turn, which removes domino 7 from a row of twelve. ``Neural'' denotes GPT-6.2 Sol for text, Gemini Omni for video and audio, and Nano Banana 3 for images. Red boxes mark skipped or repeated numbers, reversed falls and surplus pieces, and ticks mark sound onsets.}
  \label{fig:consistency}
\end{figure*}

\noindent $\blacktriangleright$ \textbf{\textit{Findings-2: \unipr{} strengthens the cross-modal coherence of interleaved answers beyond code generation alone.}}
\unipr{} consistently improves the absolute ICS over coding agents, with gains of 5.7, 4.8 and 6.2 on GPT-6.2 Sol, Claude Sonnet 5.5 and Gemini 4 Neon, respectively. Notably, Antigravity attains an SQCS comparable to that of \unipr{} (81.0 vs.\ 80.7) but a considerably lower ICS (83.2 vs.\ 89.4). This divergence reveals that semantic quality alone does not guarantee coherence across modalities. In \unipr{}, facts, entities, relations and events are declared once and shared by all outputs. In \cref{fig:cases}(b), for example, the video, the sound and the document reuse the same notes and strike times. Cross-modal consistency is thereby grounded in the representation itself, which reduces the reliance on the backbone to align separate outputs implicitly.

\begin{figure*}[t]
  \centering
  \addtocounter{figure}{1}
  \includegraphics[width=\textwidth]{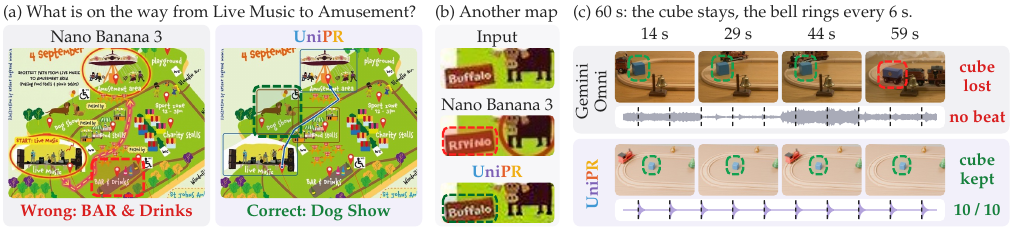}
  \caption{Fidelity to the input and consistency over time. (a) Intermediate images for a map question of RealUnify and the resulting answers of GPT-6.2 Sol. (b) A label from another map in the input and in the two intermediate images. (c) Frames and sound of a 60-second video, where dashed lines mark the expected rings. Red and green boxes mark incorrect and correct content.}
  \label{fig:fidelity}
\end{figure*}

\noindent $\blacktriangleright$ \textbf{\textit{Findings-3: Executable programs bridge understanding and visual generation more effectively than textual descriptions.}}
On RealUnify (\cref{tab:realunify}), \unipr{} achieves the highest total accuracy in both the Direct (83.9) and Stepwise (84.6) settings, surpassing BAGEL, the strongest unified model, by 48.6 and 41.7. On UEG, explicit reasoning broadly benefits existing methods, improving BAGEL from 32.7 to 47.7 and Nano Banana 3 from 76.7 to 82.8 under the guidance of GPT-6.2 Sol. These gains suggest that their performance is constrained by the transfer from understanding to generation. \unipr{} attains 86.5 in the Direct setting without a separate reasoning stage, since program synthesis inherently resolves abstract instructions into explicit entities, attributes and quantities. With the understanding model held fixed, it further outperforms the combination of GPT-6.2 Sol and Nano Banana 3 by 3.4 in the Stepwise setting. This result highlights the advantage of executable plans over textual ones, whose realization is left to the generator.

\noindent $\blacktriangleright$ \textbf{\textit{Findings-4: Programmatic images support multimodal understanding more reliably than neural images.}}
GEU exhibits the opposite trend, where visual generation frequently impairs understanding. In the Stepwise setting, seven of the eight unified models with available results degrade by up to 9.5. The degradation persists with stronger generators, as Gemini 2.5 Pro declines from 54.8 to 31.8 with GPT-Image-1, and GPT-6.2 Sol from 80.0 to 74.0 with Nano Banana 3. Using the same understanding model, \unipr{} reaches 82.2 and outperforms the latter combination by 8.2. This contrast suggests that the utility of intermediate images depends on their fidelity to the input. Neural generators resynthesize the entire image and may alter task-relevant evidence, whereas \unipr{} applies deterministic transformations to the input and preserves the content outside the intended edit. Programmatic generation therefore provides reliable visual evidence on which multimodal reasoning can build.

\section{In-Depth Analysis}
\label{sec:analysis}

We examine where the advantage of \unipr{} originates along four aspects. The neural pipeline used for comparison pairs the same backbone, GPT-6.2 Sol, with Gemini Omni~\cite{geminiomni} for video and sound and Nano Banana 3 for images. The two systems thus share the same planning ability and differ in what carries the plan. The neural pipeline passes it to each generator as a separate prompt, whereas \unipr{} expresses it as one executable program shared by all outputs.

\subsection{Consistency across Modalities}
\label{sec:ana_modality}

As shown in \cref{fig:consistency}(a), for one request with 24 falling dominoes, the neural pipeline states 24 in the text but renders 20 in the video, 16 in the image and 7 in the sound, whereas \unipr{} realizes 24 in every modality. \cref{fig:count} extends the comparison to four video generators~\cite{flux31video,geminiomni,happywan,seedance26}. As the requested number grows from 6 to 48, their counting error rises from at most 6\% to between 37\% and 66\%, while that of \unipr{} remains zero. Since the text and the prompts always specify the correct number, the errors arise in realization, because each generator samples its output from a learned distribution instead of computing it from that number. In \unipr{}, the geometry, the contact events, the sound and the text are all derived from one declared number. More objects only extend a loop in the program, so the count stays exact.

\begin{figure}[t]
  \centering
  \addtocounter{figure}{-2}
  \includegraphics[width=0.92\columnwidth]{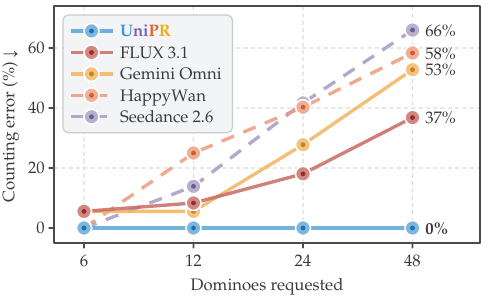}
  \caption{Counting error, defined as the mean absolute percentage deviation from the requested number of dominoes. Results are averaged over three videos per count for each video generator, all with identical prompts, and over two for \unipr{}.}
  \label{fig:count}
  \addtocounter{figure}{1}
\end{figure}

\subsection{Consistency across Turns}
\label{sec:ana_turn}

The second turn in \cref{fig:consistency}(b) removes the seventh of twelve dominoes. Across three runs, the neural pipeline changes from 14, 11 and 12 dominoes to 13, 10 and 11. The edit itself succeeds, yet every counting error of the first turn is retained, because the frame carried into the next turn records the outcome but not the intended state. \unipr{} edits the program, where this state remains explicit. The revised program retains 548 of the 595 original lines and records the removal as an additional fact, from which the remaining dominoes, the six that fall and their contacts are derived. The starting frames of the two turns differ only at the removed domino, and the sounds before the gap keep their timing. The edit is thus confined to its direct effects.

\subsection{Fidelity to the Input}
\label{sec:ana_input}

We further analyze the 100 cognitive navigation questions of RealUnify with GPT-6.2 Sol as the understanding model. Its accuracy is 90.0 from the input alone, 62.0 with the intermediate images of Nano Banana 3 and 89.0 with those of \unipr{}. Among the 90 questions answered correctly from the input, the images of Nano Banana 3 reverse 31, whereas those of \unipr{} reverse only 4. This asymmetry indicates that neural generation overwrites evidence on which the answer depends. In \cref{fig:fidelity}(a), Nano Banana 3 redraws the entire map and leads the route past the bar. On another map, it turns the label ``Buffalo'' into a meaningless string (\cref{fig:fidelity}(b)). \unipr{} overlays the route on the original pixels, so that landmarks and labels remain available for reasoning.\looseness=-1

\subsection{Consistency over Time}
\label{sec:ana_time}

We finally consider a 60-second scene with a toy train that completes a lap every 6\,s, a bell that rings at each pass and a stationary blue cube. Gemini Omni generates four chained clips, each starting from the last frame of the previous one. As \cref{fig:fidelity}(c) illustrates, the cube eventually turns into a wagon, and the rings do not follow the six-second period. A single frame does not record which objects must persist or when the next ring is due, which allows deviations to accumulate across clips, in line with the limited memory consistency reported for video generation models~\cite{memobench}. In \unipr{}, the cube stays in place, and one declared lap period determines both the motion of the train and the onset of every ring, so that all ten rings occur on time. Since each frame is computed from the program and not from its predecessor, errors do not accumulate.

\section{Conclusion}
\label{sec:conclusion}
In this paper, we present \unipr{}, a representation that captures omni-modal content in a single executable program, unifying understanding and generation in semantics and realization. Understanding writes inferred content into the program while generation executes that same program, so every modality derives from one specification that can be checked and edited. Evaluated on UniM-90, \unipr{} matches systems with dedicated generative models in semantic quality and surpasses coding agents with the same backbones in interleaved coherence. On RealUnify, it achieves stronger synergy between understanding and generation, with the highest total accuracy in both the Direct and Stepwise settings. Our analyses trace this advantage to the program itself, which keeps content consistent across modalities and turns, faithful to the input and stable over time. These results show that omni-modality need not be built into an architecture or orchestrated across specialized models, and can instead be attained through the programs that a pretrained model writes. As multimodal models advance in reasoning and coding, we believe that executable programs will become a common language of humans and models for perceiving, reasoning about and creating the world across all modalities.

\newpage
\bibliography{example_paper}

@inproceedings{anygpt,
  title = {{AnyGPT}: Unified Multimodal {LLM} with Discrete Sequence Modeling},
  author = {Zhan, Jun and Dai, Junqi and Ye, Jiasheng and Zhou, Yunhua and Zhang, Dong and Liu, Zhigeng and Zhang, Xin and Yuan, Ruibin and Zhang, Ge and Li, Linyang and Yan, Hang and Fu, Jie and Gui, Tao and Sun, Tianxiang and Jiang, Yu-Gang and Qiu, Xipeng},
  booktitle = {Proceedings of ACL},
  pages = {9637--9662},
  year = {2024}
}

@inproceedings{unifiedio2,
  title = {{Unified-IO} 2: Scaling Autoregressive Multimodal Models with Vision, Language, Audio, and Action},
  author = {Lu, Jiasen and Clark, Christopher and Lee, Sangho and Zhang, Zichen and Khosla, Savya and Marten, Ryan and Hoiem, Derek and Kembhavi, Aniruddha},
  booktitle = {Proceedings of CVPR},
  pages = {26439--26455},
  year = {2024}
}

@inproceedings{mio,
  title = {{MIO}: A Foundation Model on Multimodal Tokens},
  author = {Wang, Zekun Moore and Zhu, King and Xu, Chunpu and Zhou, Wangchunshu and Liu, Jiaheng and Zhang, Yibo and Wang, Jessie Jiashuo and Shi, Ning and Li, Siyu and Li, Yizhi and Que, Haoran and Zhang, Zhaoxiang and Zhang, Yuanxing and Zhang, Ge and Xu, Ke and Fu, Jie and Huang, Wenhao},
  booktitle = {Proceedings of EMNLP},
  pages = {5077--5099},
  year = {2025}
}

@inproceedings{nextgpt,
  title = {{NExT-GPT}: Any-to-Any Multimodal {LLM}},
  author = {Wu, Shengqiong and Fei, Hao and Qu, Leigang and Ji, Wei and Chua, Tat-Seng},
  booktitle = {Proceedings of ICML},
  pages = {53366--53397},
  year = {2024}
}

@inproceedings{showo2,
  title = {{Show-o2}: Improved Native Unified Multimodal Models},
  author = {Xie, Jinheng and Yang, Zhenheng and Shou, Mike Zheng},
  booktitle = {Proceedings of NeurIPS},
  year = {2025}
}

@inproceedings{realunify,
  title = {{RealUnify}: Do Unified Models Truly Benefit from Unification? {A} Comprehensive Benchmark},
  author = {Shi, Yang and Dong, Yuhao and Ding, Yue and Wang, Yuran and Zhu, Xuanyu and Zhou, Sheng and Liu, Wenting and Tian, Haochen and Wang, Rundong and Wang, Huanqian and Liu, Zuyan and Zeng, Bohan and Chen, Ruizhe and Wang, Qixun and Zhang, Zhuoran and Chen, Xinlong and Tong, Chengzhuo and Li, Bozhou and Liu, Qiang and Wang, Haotian and Yang, Wenjing and Zhang, Yuanxing and Wan, Pengfei and Zhang, Yifan and Liu, Ziwei},
  booktitle = {Proceedings of CVPR},
  pages = {22488--22497},
  year = {2026}
}

@inproceedings{hugginggpt,
  title = {{HuggingGPT}: Solving {AI} Tasks with {ChatGPT} and its Friends in {Hugging} {Face}},
  author = {Shen, Yongliang and Song, Kaitao and Tan, Xu and Li, Dongsheng and Lu, Weiming and Zhuang, Yueting},
  booktitle = {Proceedings of NeurIPS},
  year = {2023}
}

@inproceedings{unim,
  title = {{UniM}: A Unified Any-to-Any Interleaved Multimodal Benchmark},
  author = {Li, Yanlin and Guo, Minghui and Zhang, Kaiwen and Zhang, Shize and Zhao, Yiran and Li, Haodong and Zhou, Congyue and Zheng, Weijie and Yan, Yushen and Wu, Shengqiong and Ji, Wei and Cui, Lei and Wei, Furu and Fei, Hao and Lee, Mong-Li and Hsu, Wynne},
  booktitle = {Proceedings of CVPR},
  pages = {15902--15911},
  year = {2026}
}

@inproceedings{internsvg,
  title = {{InternSVG}: Towards Unified {SVG} Tasks with Multimodal Large Language Models},
  author = {Wang, Haomin and Yin, Jinhui and Wei, Qi and Zeng, Wenguang and Gu, Lixin and Ye, Shenglong and Gao, Zhangwei and Wang, Yaohui and Zhang, Yanting and Li, Yuanqi and Guo, Yanwen and Wang, Wenhai and Chen, Kai and Qiao, Yu and Zhang, Hongjie},
  booktitle = {Proceedings of ICLR},
  year = {2026}
}

@inproceedings{januscoder,
  title = {{JanusCoder}: Towards a Foundational Visual-Programmatic Interface for Code Intelligence},
  author = {Sun, Qiushi and Gong, Jingyang and Liu, Yang and Chen, Qiaosheng and Li, Lei and Chen, Kai and Guo, Qipeng and Kao, Ben and Yuan, Fei},
  booktitle = {Proceedings of ICLR},
  year = {2026}
}

@inproceedings{moregen,
  title = {{MoReGen}: Multi-Agent Motion-Reasoning Engine for Code-based Text-to-Video Synthesis},
  author = {Bai, Xiangyu and Liang, He and Galoaa, Bishoy and Nandi, Utsav and Moezzi, Shayda and He, Yuhang and Ostadabbas, Sarah},
  booktitle = {Proceedings of CVPR},
  pages = {7632--7642},
  year = {2026}
}

@inproceedings{scenecraft,
  title = {{SceneCraft}: An {LLM} Agent for Synthesizing {3D} Scenes as {Blender} Code},
  author = {Hu, Ziniu and Iscen, Ahmet and Jain, Aashi and Kipf, Thomas and Yue, Yisong and Ross, David A. and Schmid, Cordelia and Fathi, Alireza},
  booktitle = {Proceedings of ICML},
  pages = {19252--19282},
  year = {2024}
}

@article{igllm,
  title = {Re-Thinking Inverse Graphics With Large Language Models},
  author = {Kulits, Peter and Feng, Haiwen and Liu, Weiyang and Abrevaya, Victoria Fern{\'a}ndez and Black, Michael J.},
  journal = {Transactions on Machine Learning Research},
  year = {2024}
}

@inproceedings{viga,
  title = {Vision-as-Inverse-Graphics Agent via Interleaved Multimodal Reasoning},
  author = {Yin, Shaofeng and Ge, Jiaxin and Wang, Zora Zhiruo and Wang, Chenyang and Li, Xiuyu and Black, Michael J. and Darrell, Trevor and Kanazawa, Angjoo and Feng, Haiwen},
  booktitle = {Proceedings of ECCV},
  pages = {557--575},
  year = {2026}
}

@inproceedings{3dgpt,
  title = {{3D-GPT}: Procedural {3D} Modeling with Large Language Models},
  author = {Sun, Chunyi and Han, Junlin and Deng, Weijian and Wang, Xinlong and Qin, Zishan and Gould, Stephen},
  booktitle = {Proceedings of 3DV},
  pages = {1253--1263},
  year = {2025}
}

@article{januspro,
  title = {{Janus-Pro}: Unified Multimodal Understanding and Generation with Data and Model Scaling},
  author = {Chen, Xiaokang and Wu, Zhiyu and Liu, Xingchao and Pan, Zizheng and Liu, Wen and Xie, Zhenda and Yu, Xingkai and Ruan, Chong},
  journal = {arXiv preprint arXiv:2501.17811},
  year = {2025}
}

@article{bagel,
  title = {Emerging Properties in Unified Multimodal Pretraining},
  author = {Deng, Chaorui and Zhu, Deyao and Li, Kunchang and Gou, Chenhui and Li, Feng and Wang, Zeyu and Zhong, Shu and Yu, Weihao and Nie, Xiaonan and Song, Ziang and Shi, Guang and Fan, Haoqi},
  journal = {arXiv preprint arXiv:2505.14683},
  year = {2025}
}

@article{beers,
  title = {{Beers}: Unlocking Pixel-Space Generation in Pretrained Vision-Language Model},
  author = {Zhang, Yiqian and Hao, Xiangzhao and Song, Yi and Zhang, Yichen and Zhang, Zhenyu and Wang, Shijie and Miao, Jiaxu and Wang, Shuohuan and Yu, Jun and Yan, Junchi},
  journal = {arXiv preprint arXiv:2612.03216},
  year = {2026}
}

@article{mingomni,
  title = {{Ming-Omni}: A Unified Multimodal Model for Perception and Generation},
  author = {{Inclusion AI} and Gong, Biao and Zou, Cheng and Zheng, Chuanyang and Zhou, Chunluan and others},
  journal = {arXiv preprint arXiv:2506.09344},
  year = {2025}
}

@article{mingflash,
  title = {{Ming-Flash-Omni}: A Sparse, Unified Architecture for Multimodal Perception and Generation},
  author = {{Inclusion AI} and Ma, Bowen and Zou, Cheng and Du, ChengKun and Yan, Canxiang and others},
  journal = {arXiv preprint arXiv:2510.24821},
  year = {2025}
}

@article{unimoe2,
  title = {{Uni-MoE-2.0-Omni}: Scaling Language-Centric Omnimodal Large Model with Advanced {MoE}, Training and Data},
  author = {Li, Yunxin and Chen, Xinyu and Jiang, Shenyuan and Shi, Haoyuan and Liu, Zhenyu and Zhang, Xuanyu and Deng, Nanhao and Xu, Zhenran and Ma, Yicheng and Zhang, Meishan and Hu, Baotian and Zhang, Min},
  journal = {arXiv preprint arXiv:2511.12609},
  year = {2025}
}

@article{omniio,
  title = {{Omni-IO} Skills: Harnessing Your Agent Omni-Native},
  author = {Li, Yanlin and Hao, Mingyang and Wu, Shengqiong and Fei, Hao and Lee, Mong-Li and Hsu, Wynne},
  journal = {arXiv preprint arXiv:2609.31847},
  year = {2026}
}

@article{code2video,
  title = {{Code2Video}: A Code-centric Paradigm for Educational Video Generation},
  author = {Chen, Yanzhe and Lin, Kevin Qinghong and Shou, Mike Zheng},
  journal = {arXiv preprint arXiv:2510.01174},
  year = {2025}
}

@article{vibevideoagent,
  title = {{VibeVideoAgent}: Closing the Perceptual Loop for Code-Driven Video Generation},
  author = {Zheng, Xuanyu and Zhang, Luoyuan and Long, Yancheng and Xu, Haoyang and Diao, Muxi and Chen, Yuzhe and Jiang, Kaiyu and Wen, Bin and Gao, Tingting},
  journal = {arXiv preprint arXiv:2611.34237},
  year = {2026}
}

@article{ll3m,
  title = {{LL3M}: Large Language {3D} Modelers},
  author = {Lu, Sining and Chen, Guan and Dinh, Nam Anh and Lang, Itai and Holtzman, Ari and Hanocka, Rana},
  journal = {arXiv preprint arXiv:2508.08228},
  year = {2025}
}

@article{probingaudio,
  title = {Probing Audio-Generation Capabilities of Text-Based Language Models},
  author = {Anbazhagan, Arjun Prasaath and Kumar, Parteek and Kaur, Ujjwal and Akalin, Aslihan and Zhu, Kevin and O'Brien, Sean},
  journal = {arXiv preprint arXiv:2506.00003},
  year = {2025}
}

@article{pwm,
  title = {Programmable World Model},
  author = {Huang, Zheng-Hui and Lin, Guixu and Lin, Jiacheng and Huang, Yi-Chuan and Yu, Ruihan and Niu, Muyao and Yang, Siqi and Liu, Yu-Lun and Chuang, Yung-Yu and Zhang, Kaipeng and Wang, Zhixiang},
  journal = {arXiv preprint arXiv:2609.10540},
  year = {2026}
}

@article{coder,
  title = {Code Plans, Diffusion Renders: Open-Ended Generative World Modeling},
  author = {Fang, Zixun and Shao, Yawen and Zhu, Kai and Xiao, Jie and Chen, Shihan and Liu, Yu and Fu, Xueyang and Cao, Yang and Zhai, Wei and Zha, Zheng-Jun},
  journal = {arXiv preprint arXiv:2609.26458},
  year = {2026}
}

@article{4dcodebench,
  title = {{4DCodeBench}: Benchmarking Agents on Inverse Graphics of Dynamic Scenes},
  author = {Shen, Ruihong and Kova{\v{c}}i{\v{c}}, {\v{Z}}iga and Kulits, Peter and Wang, Xingrui and Li, Zizhang and Tenenbaum, Joshua B. and Yuille, Alan and Chen, Jieneng and Wu, Jiajun},
  journal = {arXiv preprint arXiv:2610.03715},
  year = {2026}
}

@inproceedings{sketchpad,
  title = {Visual Sketchpad: Sketching as a Visual Chain of Thought for Multimodal Language Models},
  author = {Hu, Yushi and Shi, Weijia and Fu, Xingyu and Roth, Dan and Ostendorf, Mari and Zettlemoyer, Luke and Smith, Noah A. and Krishna, Ranjay},
  booktitle = {Proceedings of NeurIPS},
  pages = {139348--139379},
  year = {2024}
}

@article{qwensvg,
  title = {{Qwen-SVG}: Unified Vision-Language-Audio Generation via Pure Code Representation},
  author = {Zhang, Zekai and Zhang, Yanran and Yin, Shengming and Yan, Kun and Xu, Xiao and Liu, Dayiheng and Zheng, Bo and Wu, Chenfei},
  journal = {arXiv preprint arXiv:2612.15631},
  year = {2026}
}

@article{omnisyntax,
  title = {{OmniSyntax}: Code as a Unified Multimodal Representation for Agents},
  author = {Ban, Yuanhao and Zhou, Hengguang and Feng, Jiaqi and Pei, Xiaohuan and Cui, Justin and Hsieh, Cho-Jui},
  journal = {arXiv preprint arXiv:2612.15424},
  year = {2026}
}

@inproceedings{omnigen2,
  title = {{OmniGen2}: Towards Instruction-Aligned Multimodal Generation},
  author = {Wu, Chenyuan and Wang, Jiahao and Zheng, Pengfei and Yan, Ruiran and Xiao, Shitao and Luo, Xin and Wang, Yueze and Li, Wanli and Jiang, Xiyan and Liu, Yexin and Zhou, Junjie and Xia, Ziyi and Liu, Ze and Li, Chaofan and Deng, Haoge and Luo, Kun and Zhang, Bo and Zhang, Jiajun and Liu, Dong and Lian, Defu and Wang, Xinlong and Wang, Zhongyuan and Huang, Tiejun and Liu, Zheng},
  booktitle = {Proceedings of CVPR},
  pages = {21964--21975},
  year = {2026}
}

@inproceedings{onecat,
  title = {{OneCAT}: Decoder-Only Auto-Regressive Model for Unified Understanding and Generation},
  author = {Li, Han and Peng, Xinyu and Wang, Yaoming and Peng, Zelin and Chen, Xin and Weng, Rongxiang and Wang, Jingang and Cai, Xunliang and Dai, Wenrui and Xiong, Hongkai},
  booktitle = {Proceedings of CVPR},
  pages = {30235--30245},
  year = {2026}
}

@article{uniworldv1,
  title = {{UniWorld-V1}: High-Resolution Semantic Encoders for Unified Visual Understanding and Generation},
  author = {Lin, Bin and Li, Zongjian and Cheng, Xinhua and Niu, Yuwei and Ye, Yang and He, Xianyi and Yuan, Shenghai and Yu, Wangbo and Wang, Shaodong and Ge, Yunyang and Pang, Yatian and Yuan, Li},
  journal = {arXiv preprint arXiv:2506.03147},
  year = {2025}
}

@article{ovisu1,
  title = {{Ovis-U1} Technical Report},
  author = {Wang, Guo-Hua and Zhao, Shanshan and Zhang, Xinjie and Cao, Liangfu and Zhan, Pengxin and Duan, Lunhao and Lu, Shiyin and Fu, Minghao and Chen, Xiaohao and Zhao, Jianshan and Li, Yang and Chen, Qing-Guo},
  journal = {arXiv preprint arXiv:2506.23044},
  year = {2025}
}

@article{gemini25pro,
  title = {{Gemini} 2.5: Pushing the Frontier with Advanced Reasoning, Multimodality, Long Context, and Next Generation Agentic Capabilities},
  author = {Comanici, Gheorghe and Bieber, Eric and Schaekermann, Mike and Pasupat, Ice and Sachdeva, Noveen and Dhillon, Inderjit and others},
  journal = {arXiv preprint arXiv:2507.06261},
  year = {2025}
}

@article{gpt5mini,
  title = {{OpenAI} {GPT-5} System Card},
  author = {Singh, Aaditya and Fry, Adam and Perelman, Adam and Tart, Adam and Ganesh, Adi and El-Kishky, Ahmed and others},
  journal = {arXiv preprint arXiv:2601.03267},
  year = {2025}
}

@techreport{gpt62,
  title = {{GPT-6.2} System Card},
  author = {{OpenAI}},
  institution = {OpenAI},
  year = {2026},
  url = {https://deploymentsafety.openai.com/gpt-6-2-astra-sol}
}

@techreport{gptimage1,
  title = {Introducing Our Latest Image Generation Model in the {API}},
  author = {{OpenAI}},
  institution = {OpenAI},
  year = {2025},
  url = {https://openai.com/index/image-generation-api/}
}

@techreport{codex,
  title = {Introducing the {Codex} App},
  author = {{OpenAI}},
  institution = {OpenAI},
  year = {2026},
  url = {https://openai.com/index/introducing-the-codex-app/}
}

@techreport{claudecode,
  title = {Best Practices for {Claude Code}},
  author = {{Anthropic}},
  institution = {Anthropic},
  year = {2026},
  url = {https://code.claude.com/docs/en/best-practices}
}

@techreport{sonnet55,
  title = {{Claude Sonnet 5.5} System Card},
  author = {{Anthropic}},
  institution = {Anthropic},
  year = {2026},
  url = {https://www.anthropic.com/claude-sonnet-5-5-system-card}
}

@techreport{antigravity,
  title = {Introducing {Google Antigravity}, a New Era in {AI}-Assisted Software Development},
  author = {{Google}},
  institution = {Google},
  year = {2025},
  url = {https://antigravity.google/blog/introducing-google-antigravity/}
}

@techreport{neon4,
  title = {{Gemini 4 Neon} Model Card},
  author = {{Google DeepMind}},
  institution = {Google DeepMind},
  year = {2026},
  url = {https://deepmind.google/models/model-cards/gemini-4-neon/}
}

@techreport{gemini31pro,
  title = {{Gemini 3.1 Pro} Model Card},
  author = {{Google DeepMind}},
  institution = {Google DeepMind},
  year = {2026},
  url = {https://deepmind.google/models/model-cards/gemini-3-1-pro/}
}

@techreport{nanobanana3,
  title = {{Nano Banana 3} Model Card},
  author = {{Google DeepMind}},
  institution = {Google DeepMind},
  year = {2026},
  url = {https://deepmind.google/models/model-cards/nano-banana-3/}
}

@techreport{geminiomni,
  title = {{Gemini Omni 1.2 Flash} Model Card},
  author = {{Google DeepMind}},
  institution = {Google DeepMind},
  year = {2026},
  url = {https://deepmind.google/models/model-cards/gemini-omni-1-2-flash/}
}

@misc{flux31video,
  title = {Introducing {FLUX 3.1 Video}},
  author = {{Black Forest Labs}},
  year = {2026},
  howpublished = {\url{https://bfl.ai/blog/flux-3-1-video}}
}

@misc{happywan,
  title = {From Brief to Final Cut: {HappyWan} Is Now Available},
  author = {{Alibaba Cloud}},
  year = {2026},
  howpublished = {\url{https://www.alibabacloud.com/blog/603885}}
}

@misc{seedance26,
  title = {{Seedance 2.6}: Native {4K} {AI} Video Generation},
  author = {{ByteDance}},
  year = {2026},
  howpublished = {\url{https://ai.byteplus.com/en/activity/seedance2-6}}
}

@article{vgubench,
  title = {Can Unified Generation and Understanding Models Maintain Semantic Equivalence Across Different Output Modalities?},
  author = {Jiang, Hongbo and Li, Jie and Shen, Yunhang and Dai, Pingyang and Sun, Xing and Cao, Haoyu and Cao, Liujuan},
  journal = {arXiv preprint arXiv:2602.23711},
  year = {2026}
}

@inproceedings{memobench,
  title = {{MemoBench}: Benchmarking World Modeling in Dynamically Changing Environments},
  author = {Chen, Haoyu and Zhou, Kaichen and Hua, Hang and Zhang, Kaile and Qian, Jingwen and Ma, Wufei and Chen, Haonan and Liu, Chunjiang and Zhao, Yizhou and Wang, Xiaoyuan and Li, Weiyue and Yuille, Alan and Liang, Paul Pu and Du, Yilun},
  booktitle = {Proceedings of ECCV},
  pages = {658--676},
  year = {2026}
}

@misc{blender,
  title = {{Blender}: A {3D} Modelling and Rendering Package},
  author = {{Blender Online Community}},
  howpublished = {\url{https://www.blender.org}},
  year = {2026}
}

@misc{kokoro,
  title = {{Kokoro-82M}},
  author = {{hexgrad}},
  howpublished = {\url{https://huggingface.co/hexgrad/Kokoro-82M}},
  year = {2025}
}

@article{qwen38omni,
  title = {{Qwen3.8-Omni}: Towards Native Omni-Modal Agents},
  author = {{Qwen Team}},
  journal = {arXiv preprint arXiv:2609.25611},
  year = {2026}
}

@misc{espeak,
  title = {{eSpeak NG}},
  author = {{eSpeak NG Contributors}},
  howpublished = {\url{https://github.com/espeak-ng/espeak-ng}},
  year = {2026}
}

@article{evidence2action,
  title = {From Evidence to Action: How Tool-Using Agents Fail},
  author = {Lin, Hongzhan and Cao, Shidong and Luo, Ziyang and Chai, Wenhao and Lee, Mong-Li and Hsu, Wynne},
  journal = {arXiv preprint arXiv:2610.07753},
  year = {2026}
}

@article{factarena,
  title = {Towards Comprehensive Stage-wise Benchmarking of Large Language Models in Fact-Checking},
  author = {Lin, Hongzhan and Chen, Zixin and Shen, Zhiqi and Luo, Ziyang and Ye, Zhen and Ma, Jing and Chua, Tat-Seng and Xu, Guandong},
  journal = {arXiv preprint arXiv:2601.02669},
  year = {2026}
}
\bibliographystyle{icml2027}

\newpage
\appendix
\onecolumn

\section{Implementation Details}
\label{app:impl}

\subsection{Models and Compilation Settings}
\label{app:settings}
A single backbone serves as reader, writer and reviewer without fine-tuning. Each program is reviewed on low-resolution drafts for at most five revisions, and the final version is compiled with the settings in \cref{tab:app_settings}. Scenes are rendered by path tracing in Blender~\cite{blender}, figures are produced by plotting, vector-graphics or web code, and documents are typeset in \LaTeX{}. Music and sound effects are computed as waveforms from the events of the program. For speech, the program specifies the words, voice and onset of each utterance, and Kokoro-82M~\cite{kokoro} is called as a tool to convert them into audio.

\begin{table}[h]
  \centering
  \fontsize{9}{11}\selectfont
  \setlength{\tabcolsep}{1.5mm}
  \renewcommand{\arraystretch}{1.25}
  \caption{Default compilation settings. A program may adjust size, sampling and frame rate to the request.}
  \label{tab:app_settings}
  \begin{tabular}{ll}
    \toprule
    \textbf{Setting} & \textbf{Value} \\
    \midrule
    Revisions $K$ & 5 \\
    Crash repairs per revision & 3 \\
    Temperature (Gemini 4 Neon) & 0.4 for writing, 0.2 for reviewing \\
    Renderer & Blender 5.2 or 5.3, Cycles with denoising \\
    Draft & 256 pixels, 8 samples per pixel \\
    Image & 512 pixels on the longer side, 128 samples per pixel \\
    Video & $854\times480$ pixels, 24 frames per second, 32 samples per pixel \\
    Audio & 48\,kHz, mono, $-16$\,LUFS \\
    Speech & Kokoro-82M \\
    Document & PDF \\
    3D asset & GLB \\
    \bottomrule
  \end{tabular}
\end{table}

\subsection{Decompilation}
\label{app:inversion}
In images, every entity is grounded by a bounding box. Videos are read through eight evenly spaced keyframes, on which the track of each entity is recorded, together with the sound track. For audio, the onsets of non-speech sounds are detected from the waveform, and each sound is described by its strength, decay and dominant frequencies. The detected events are resynthesized and compared with the recording as a check. Speech is transcribed into timed utterances. Documents are converted into \LaTeX{} source page by page, and 3D assets are rendered from four viewpoints and read as images. Each value in the resulting layer carries its provenance, which distinguishes values measured from the signal, such as onset times, from values perceived by the backbone, such as colors and counts. The writer receives the declarative layer together with the original media.

\section{Evaluation Details}
\label{app:bench}

\subsection{Metrics}
\label{app:metrics}
\noindent \textbf{Metrics on UniM-90.}
We adopt the metrics of UniM~\cite{unim}. The Semantic-Quality Coupled Score (SQCS) measures semantic correctness together with generation quality, and the Interleaved Coherence Score (ICS) measures the coherence of the whole answer. The Strict Structure Score (StS) and the Lenient Structure Score (LeS) measure whether an answer contains the required modalities, where StS considers the number of items in each modality and LeS considers only the modality types. The support rate $\tau$ is the percentage of instances whose inputs a method can process. Absolute scores are averaged over the supported instances, and relative scores multiply them by $\tau$. Following UniM, the media in an answer are first converted into textual descriptions. We use Qwen3.8-Omni-Flash~\cite{qwen38omni} to describe audio and video, and GPT-5 mini to describe a rendered preview of each 3D asset. The judge is GPT-5 mini~\cite{gpt5mini}.

\noindent \textbf{Metrics on RealUnify.}
We report accuracy in two settings. In the Direct setting, a method responds end to end, and in the Stepwise setting, understanding and generation are performed in sequence. Generated images are judged by Gemini 3.1 Pro~\cite{gemini31pro}, while those in the RealUnify paper are judged by Gemini 2.5 Pro~\cite{gemini25pro}.

\subsection{Baselines}
\label{app:baselines}
\noindent \textbf{UniM-90.}
Each method is evaluated on the instances whose inputs it can process, which determines $\tau$. Codex and Claude Code process text, images, code and documents, and answer 36 instances. Antigravity also processes audio and video and answers 88. These coding agents write and execute their own code without access to the web or to external rendering software. UniMA follows its original pipeline of understanding and generation and answers the 72 instances without document or 3D inputs, while Omni-IO answers all 90. Both rely on Gemini 4 Hydrogen to understand audio and video, and on Nano Banana 2.1, Wan 3.0 and Gemini TTS to generate images, videos and speech. Omni-IO further uses Lyria for music. Ming-lite-omni 1.5 answers 67 instances. \unipr{} answers all 90 instances with Gemini 4 Neon. With GPT-6.2 Sol and Claude Sonnet 5.5, it answers 38, namely the 36 instances of the coding agents and two with 3D inputs, which are read through rendered views.

\noindent \textbf{RealUnify.}
A UEG instance is counted as correct only if the generated image satisfies every question of the official checklist. Five GEU instances lack their input image in the public release, which leaves 395 in our evaluation. The total is the mean accuracy over the ten categories. In the Direct setting, \unipr{} writes the program for UEG without a draft answer, and the backbone answers GEU from the input image in a single call, so that \unipr{} and GPT-6.2 Sol share the same GEU accuracy. In the Stepwise setting, \unipr{} first composes the draft answer for UEG, and for GEU it renders intermediate images in up to four rounds before answering.

\section{Cases across Modalities}
\label{app:cases}
\begin{figure}[p]
  \centering
  \includegraphics[width=\textwidth]{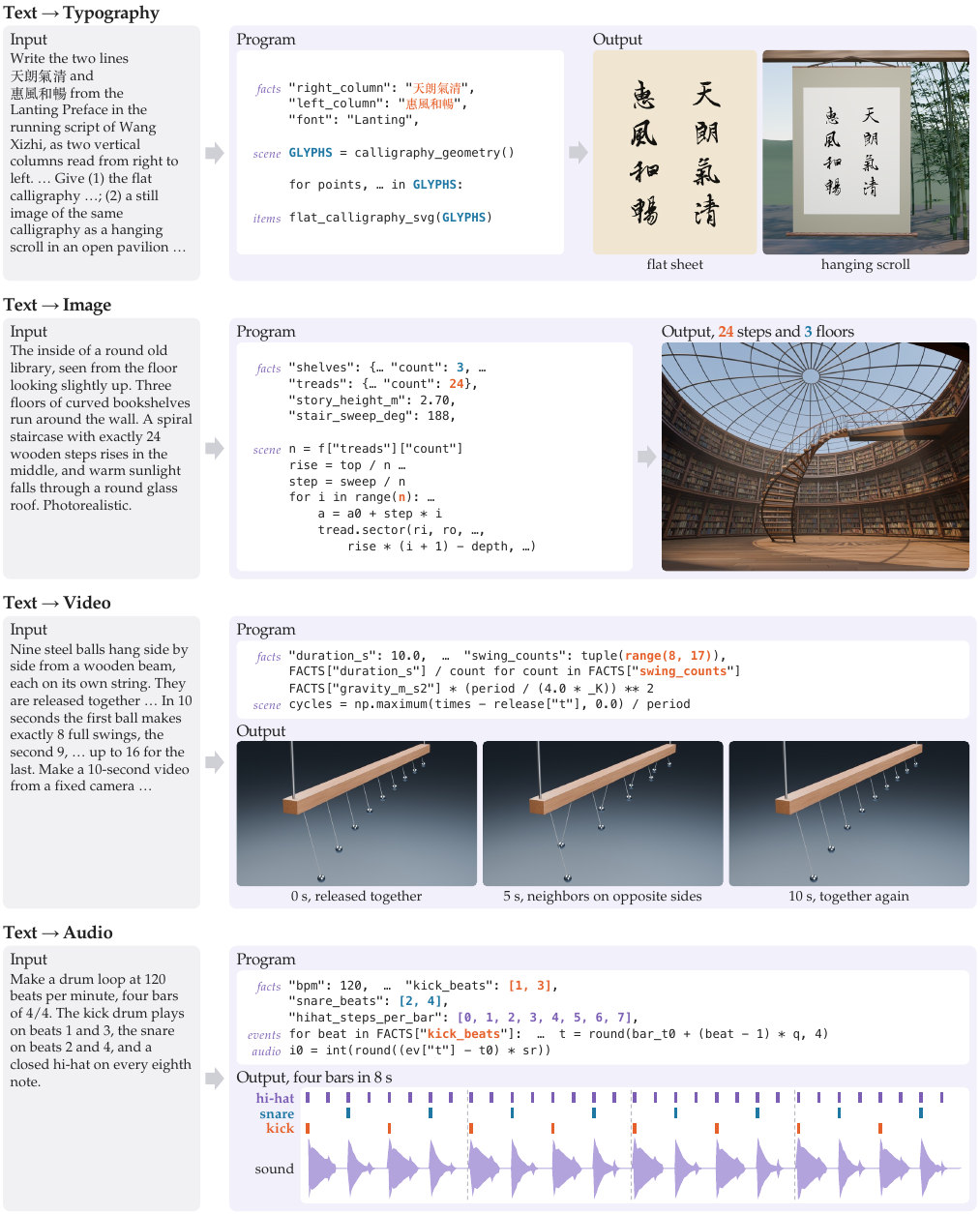}
  \caption{Cases with text input. Matching colors mark the same quantity in the program and the output.}
  \label{fig:app_cases_a}
\end{figure}

\begin{figure}[p]
  \centering
  \includegraphics[width=\textwidth]{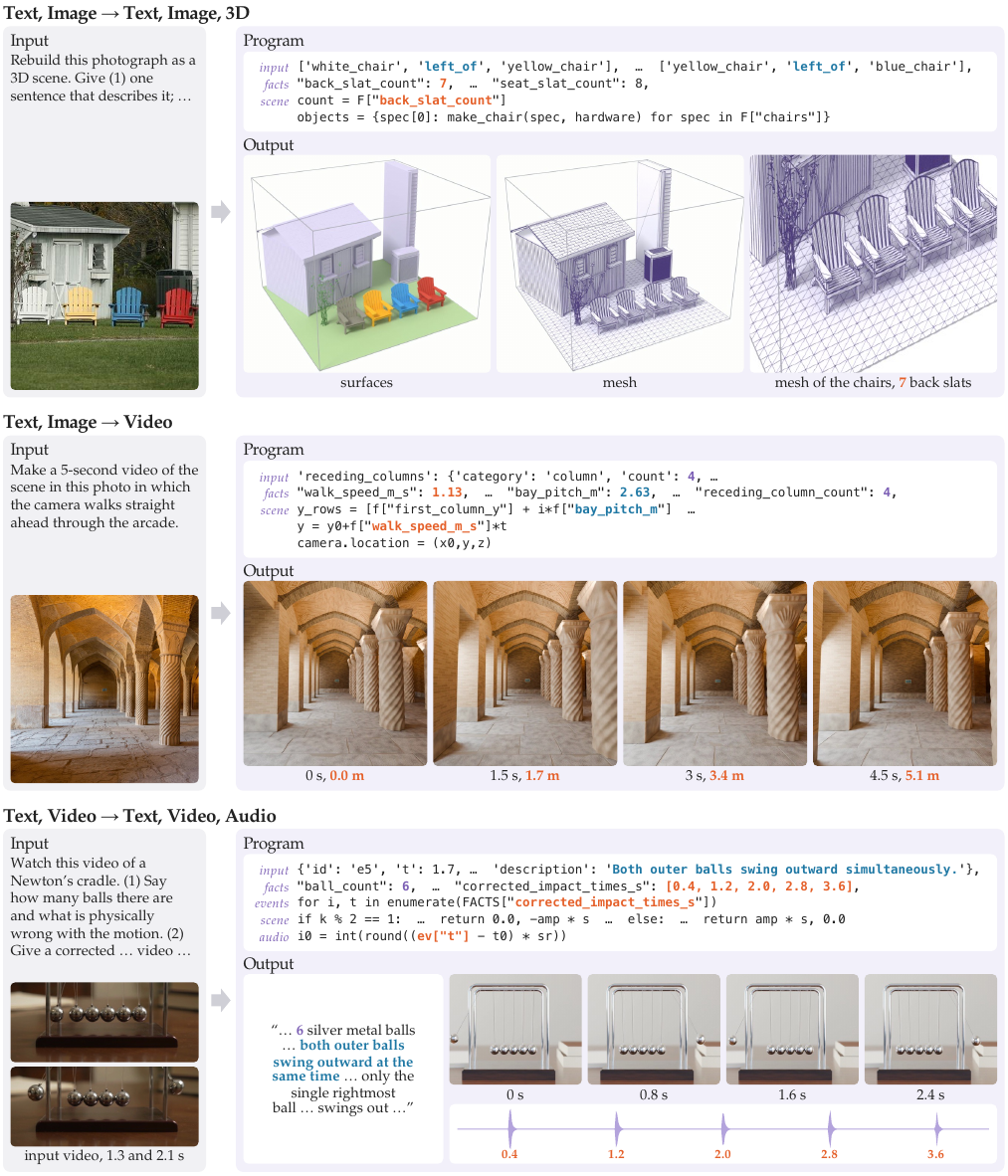}
  \caption{Cases with image or video input. \textit{input} marks lines of the decompiled layer.}
  \label{fig:app_cases_b}
\end{figure}

\begin{figure}[p]
  \centering
  \includegraphics[width=\textwidth]{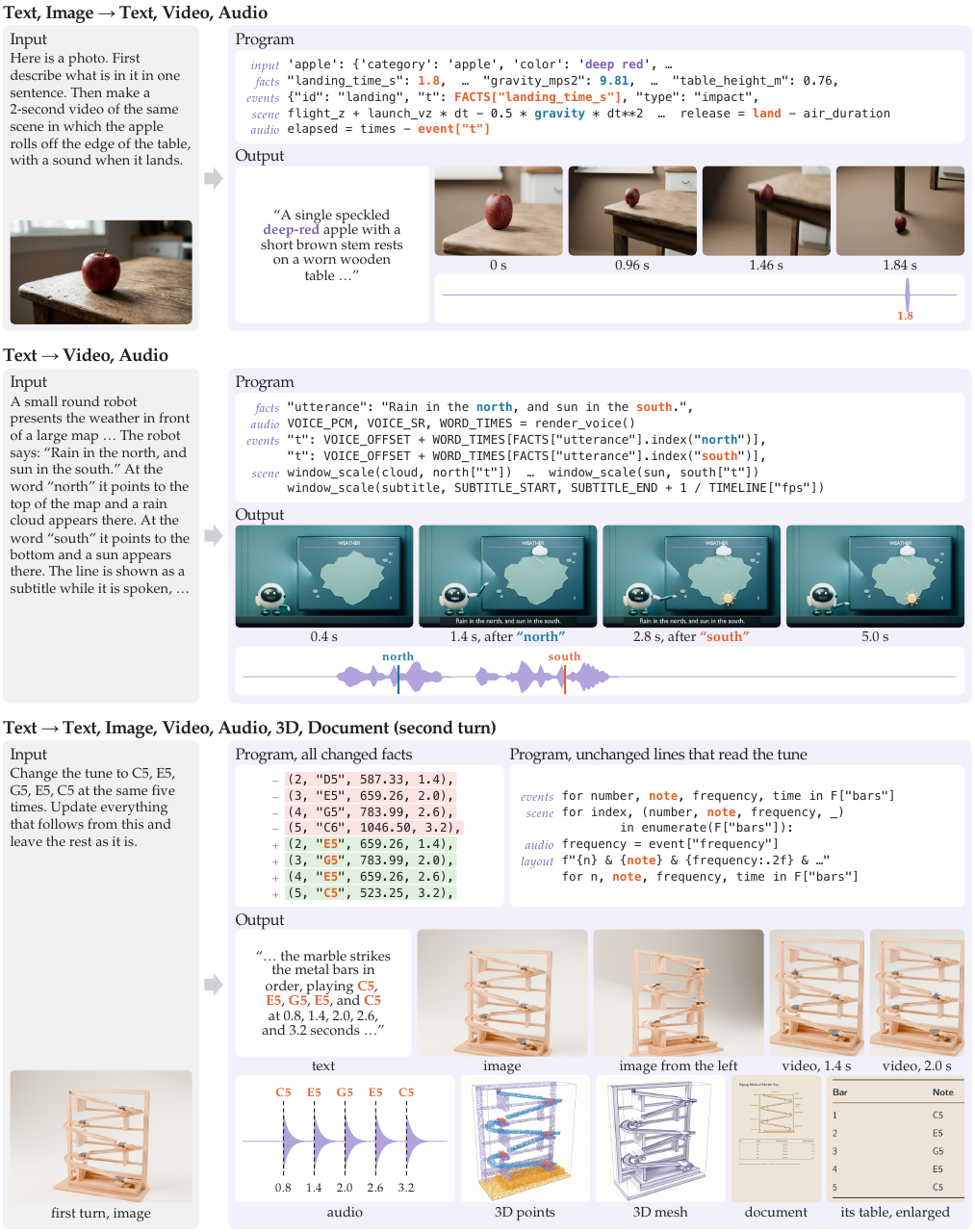}
  \caption{Cases with several output modalities. In the last case, removed and added lines are marked by $-$ and $+$.}
  \label{fig:app_cases_c}
\end{figure}

\cref{fig:app_cases_a,fig:app_cases_b,fig:app_cases_c} present ten cases that cover different combinations of input and output modalities. Each case shows the input, the decisive lines of the program and the compiled output. The labels beside the code name the corresponding parts of the program, and \textit{input} marks the layer decompiled from the input. Matching colors trace a quantity from the program to the output. The Newton's cradle and the drum loop are programmed by Gemini 4 Neon, and the other cases by GPT-6.2 Sol. The photograph of the apple is generated by Nano Banana 2.1, and the input video of the cradle by Gemini Omni. The calligraphy uses character outlines traced from a Tang dynasty copy of the Lanting Preface, and the robot is voiced by eSpeak~NG~\cite{espeak}.

\section{Examples from UniM-90 and RealUnify}
\label{app:examples}
\begin{figure}[p]
  \centering
  \includegraphics[width=\textwidth]{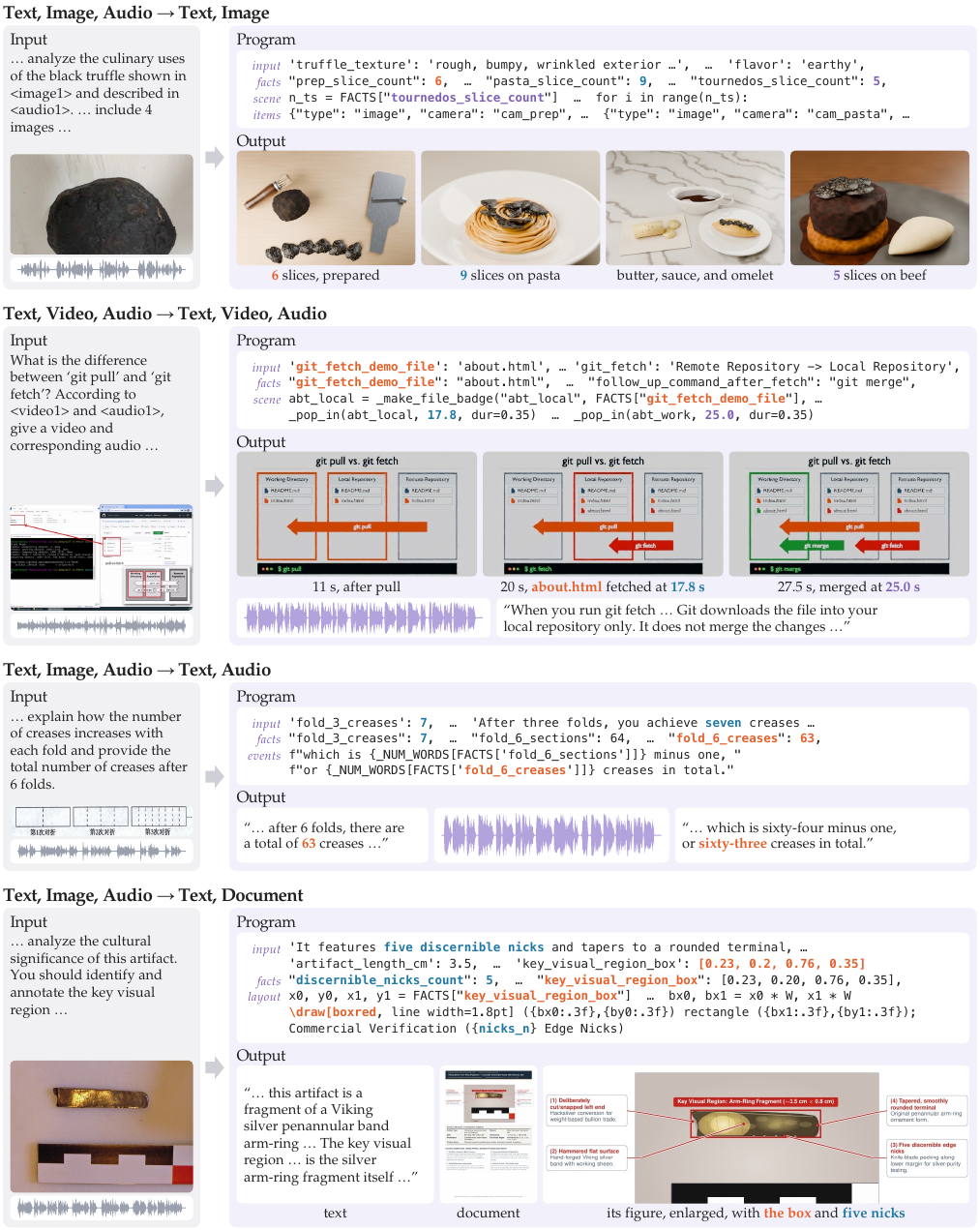}
  \caption{Answers to four questions from UniM-90. Matching colors link the program to the output.}
  \label{fig:app_unim_a}
\end{figure}

\begin{figure}[p]
  \centering
  \includegraphics[width=\textwidth]{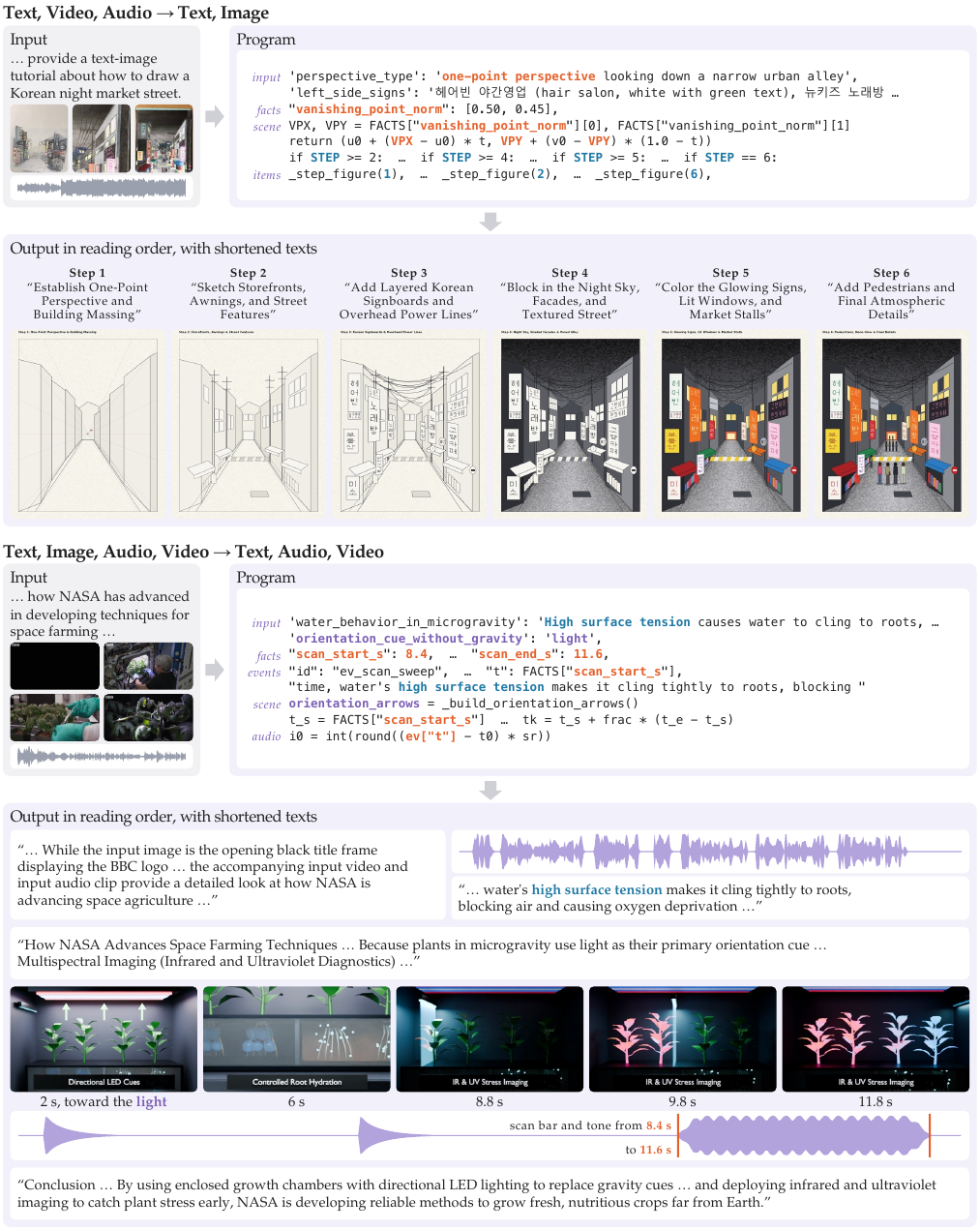}
  \caption{Complete interleaved answers to two questions from UniM-90. Longer texts are shortened.}
  \label{fig:app_unim_b}
\end{figure}

\noindent \textbf{UniM-90.}
\cref{fig:app_unim_a} presents four answers to questions from UniM-90, whose main outputs are images, a video, speech and a document, and \cref{fig:app_unim_b} shows two complete interleaved answers. All programs are written by Gemini 4 Neon. The report on the Viking arm ring shows how a program combines evidence from different modalities. The narration supplies the number of edge nicks, the photograph supplies the bounding box of the fragment, and the annotated figure and the report are typeset from the same facts. The two interleaved answers show how the items of one answer stay consistent. The six images of the drawing tutorial are produced by one drawing script with an increasing step index, so they share a single vanishing point, and the elements of each step keep their positions in the following steps. In the answer on space farming, the scan bar and the accompanying tone read the same start and end times and remain synchronized.

\begin{figure}[p]
  \centering
  \includegraphics[width=\textwidth]{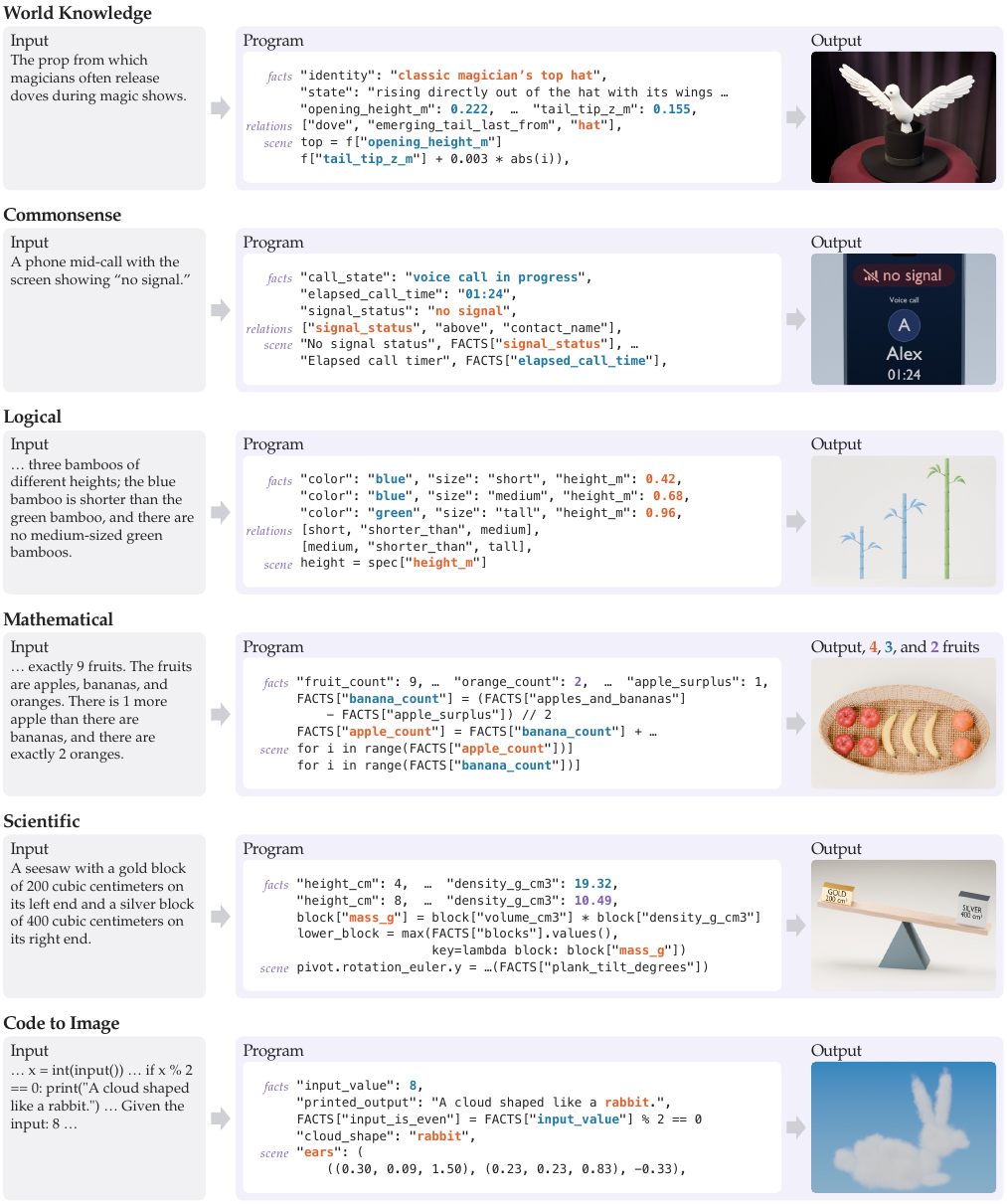}
  \caption{Examples of the six UEG categories of RealUnify.}
  \label{fig:app_realunify_a}
\end{figure}

\begin{figure}[p]
  \centering
  \includegraphics[width=\textwidth]{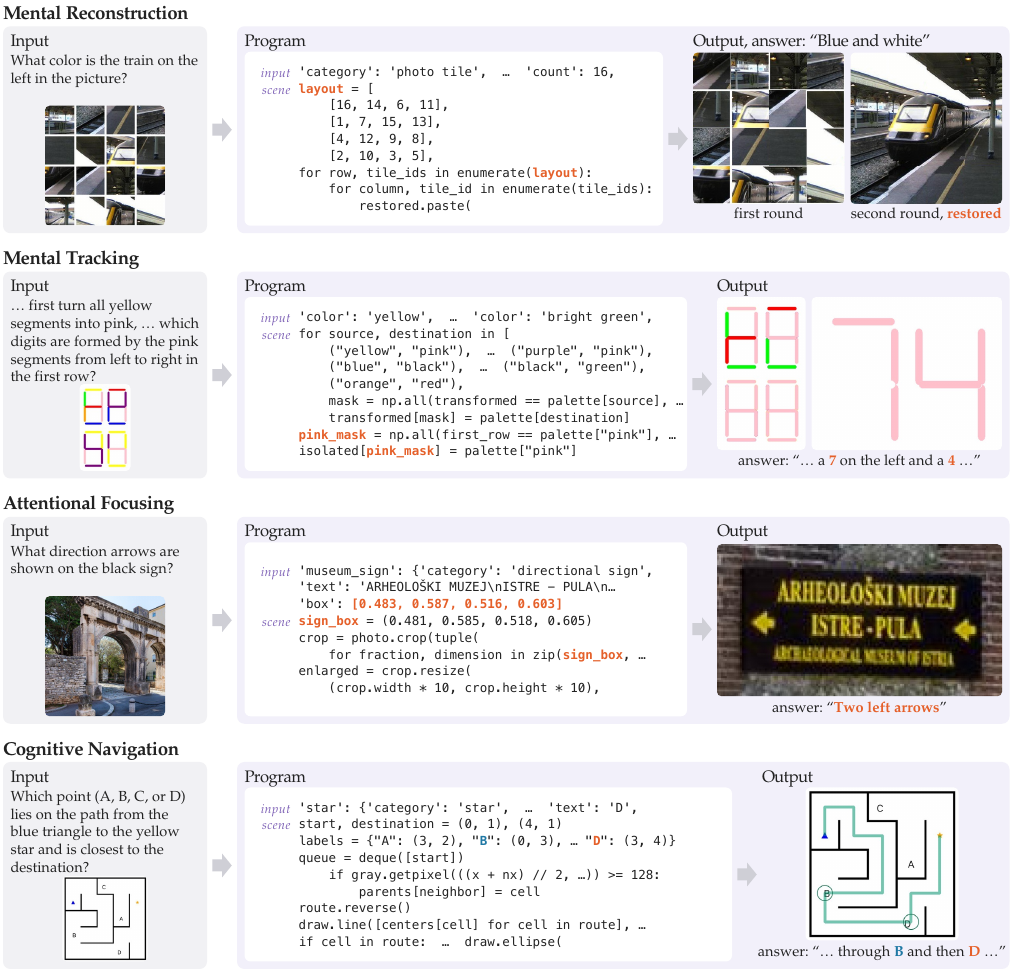}
  \caption{Examples of the four GEU categories of RealUnify. The model answers after viewing the compiled image.}
  \label{fig:app_realunify_b}
\end{figure}

\noindent \textbf{RealUnify.}
\cref{tab:app_realunify} reports the accuracy in each category, and \cref{fig:app_realunify_a,fig:app_realunify_b} show one correctly solved instance per category in the Stepwise setting. \unipr{} outperforms the combination of GPT-6.2 Sol and Nano Banana 3 in eight of the ten categories. On UEG, the largest margin is 16.0 points in mathematical reasoning, where correctness depends on exact quantities. In the fruit basket, the numbers of apples and bananas are solved from the constraints in the prompt and then control the loops that create the objects. The combination leads in world knowledge by 5.0 points. In three of the six errors of \unipr{} in this category, the image depicts another object that also fits the prompt, such as a desert tortoise in place of a camel. On GEU, the largest margin is 27.0 points in cognitive navigation. Drawing the route with Nano Banana 3 lowers the accuracy of GPT-6.2 Sol from 90.0 to 62.0, whereas \unipr{} reaches 89.0. In the maze example, the program searches the pixels of the given image and draws the route on top of it, which leaves the walls and labels unchanged.

\begin{table}[p]
  \centering
  \caption{Accuracy (\%) on RealUnify by category. The best results in each setting are in \textbf{bold}.}
  \label{tab:app_realunify}
  \fontsize{8.5}{10}\selectfont
  \setlength{\tabcolsep}{1.55mm}
  \renewcommand{\arraystretch}{1.2}
  \setlength{\aboverulesep}{0pt}
  \setlength{\belowrulesep}{0pt}
  \begin{tabular}{l !{\color{black!16}\vrule width 0.45pt} cccccc !{\color{black!16}\vrule width 0.45pt} cccc}
    \toprule
    \multirow{2}{*}[-1.5pt]{\textbf{Method}} & \multicolumn{6}{c!{\color{black!16}\vrule width 0.45pt}}{\rule{0pt}{10pt}\textbf{UEG $\uparrow$}} & \multicolumn{4}{c}{\textbf{GEU $\uparrow$}} \\[2pt]
    \cmidrule[\lightrulewidth](lr){2-7} \cmidrule[\lightrulewidth](lr){8-11}
    & \rule{0pt}{10pt}World & Common. & Logical & Math. & Scientific & Code & Reconstr. & Tracking & Focusing & Navigation \\[2pt]
    \midrule
    \multicolumn{11}{>{\columncolor{catgray}}l}{\textit{Direct}} \\
    Nano Banana 3 & 96.0 & \textbf{74.0} & \textbf{83.0} & 60.0 & 64.0 & 83.0 & --- & --- & --- & --- \\
    GPT-6.2 Sol & --- & --- & --- & --- & --- & --- & \textbf{44.0} & \textbf{98.9} & \textbf{87.0} & \textbf{90.0} \\
    \textbf{\uniprlogo{}} & \textbf{98.0} & 72.0 & 82.0 & \textbf{98.0} & \textbf{72.0} & \textbf{97.0} & \textbf{44.0} & \textbf{98.9} & \textbf{87.0} & \textbf{90.0} \\
    \midrule
    \multicolumn{11}{>{\columncolor{catgray}}l}{\textit{Stepwise}} \\
    GPT-6.2 Sol + Nano Banana 3 & \textbf{99.0} & 73.0 & 82.0 & 82.0 & 65.0 & 96.0 & \textbf{57.0} & 98.9 & 78.0 & 62.0 \\
    \textbf{\uniprlogo{}} & 94.0 & \textbf{74.0} & \textbf{85.0} & \textbf{98.0} & \textbf{67.0} & \textbf{99.0} & 56.0 & \textbf{100.0} & \textbf{84.0} & \textbf{89.0} \\
    \bottomrule
  \end{tabular}
\end{table}

\clearpage
\section{Failure Cases}
\label{app:failures}
\begin{figure}[h]
  \centering
  \includegraphics[width=\textwidth]{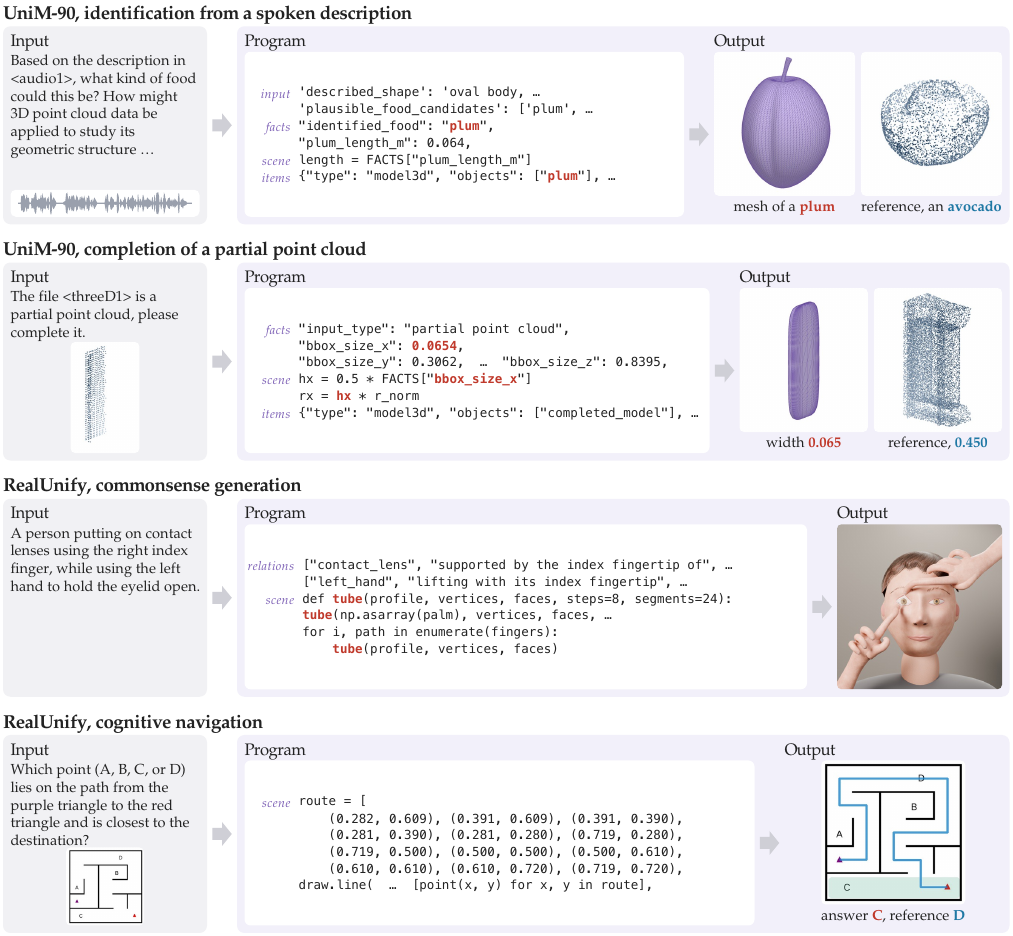}
  \caption{Failure cases. Red marks the source of each error and blue the reference.}
  \label{fig:app_failures}
\end{figure}

\cref{fig:app_failures} shows four failures together with the program lines behind them. The first two originate in the interpretation of the input. The spoken description fits several fruits, and the program declares a plum where the reference is an avocado. The text and the 3D model both follow this declaration and therefore repeat the error. In the second case, the partial point cloud covers only one side of the object, while the program takes its bounding box as the extent of the complete object, which yields a width of 0.065 instead of 0.450. The third failure concerns the realization. The palm and the fingers are built from tubes along given curves, which follow the declared arrangement but lack natural anatomy. Organic shapes are difficult to specify by explicit geometry, which limits the realism of compiled images of people. In the last case, the route drawn by the program passes point D, yet the model answers C after viewing the image. The four failures thus arise at three different steps, namely the reading of the input, the construction of geometry and the reading of the compiled image, and the program shows which step is responsible.

\end{document}